\pdfoutput=1
\documentclass{article}

\usepackage[preprint]{neurips_2026}

\usepackage[utf8]{inputenc}
\usepackage[T1]{fontenc}
\usepackage{amsmath,amssymb,amsthm}
\usepackage{mathtools}
\usepackage{bm}
\usepackage{booktabs}
\usepackage{array}
\usepackage{tabularx}
\usepackage{multirow}
\usepackage{graphicx}
\usepackage{nicefrac}
\usepackage{microtype}
\usepackage{xcolor}
\usepackage{enumitem}
\usepackage{placeins}
\usepackage{flafter}
\usepackage[colorlinks=true,citecolor=blue!55!black,linkcolor=blue!55!black,urlcolor=blue!55!black,pdftitle={LoopEdit: Breaking Reasoning Loop Attractors via Single-Token Weight Editing},pdfauthor={Qihong Lin, Dong Xu, Huabing Yan}]{hyperref}
\usepackage{url}

\newtheoremstyle{propstyle}{8pt plus 2pt minus 1pt}{6pt plus 2pt minus 1pt}{\itshape}{}{\bfseries}{.}{.5em}{}
\theoremstyle{propstyle}
\newtheorem{proposition}{Proposition}

\newcommand{\E}{\mathbb{E}}
\newcommand{\R}{\mathbb{R}}
\newcommand{\KL}{D_{\mathrm{KL}}}
\newcommand{\Dedit}{\mathcal{D}_{\mathrm{edit}}}
\newcommand{\Dclean}{\mathcal{D}_{\mathrm{clean}}}
\newcommand{\Lmax}{L_{\max}}
\newcommand{\closethink}{\texttt{</think>}}
\newcommand{\LoopEdit}{LoopEdit}
\newcommand{\StratEdit}{StratEdit}
\newcommand{\seqarrow}{\mskip1.5mu\to\mskip1.5mu}
\newcommand{\bseqarrow}{\mskip1.5mu\bm{\to}\mskip1.5mu}
\newcommand{\bseqedit}[1]{$\text{\textbf{\StratEdit(#1)}}\bseqarrow\text{\textbf{\LoopEdit}}$}
\newcommand{\bseqshort}[1]{$\text{\textbf{SE(#1)}}\bseqarrow\text{\textbf{LE}}$}

\setlist[itemize]{leftmargin=1.4em,itemsep=2pt,topsep=3pt}
\setlist[enumerate]{leftmargin=1.6em,itemsep=2pt,topsep=3pt}

\title{LoopEdit: Breaking Reasoning Loop Attractors via Single-Token Weight Editing}

\author{%
  Qihong Lin\qquad Dong Xu\qquad Huabing Yan\thanks{Corresponding author.} \\
  Huawei Technologies Co., Ltd. \\
  \texttt{\{linqihong1, xudong25, yanhuabing\}@huawei.com}
}

\begin{document}

\maketitle

\begin{abstract}
Reasoning models post-trained with reinforcement learning rarely loop under $T=1.0$ sampling, yet frequently collapse into verbatim \textbf{periodic repetition loops} under greedy ($T=0$) or low-temperature decoding. Fixed-weight probes across three model scales show that these cycles are weight-locked attractors rather than single-token slips: even when we replace the copied token at the most uncertain fork without altering weights, 79\%--88\% of trajectories re-enter a periodic cycle. We introduce \textbf{\LoopEdit{}}, a single-token weight-editing method requiring no human pivot demonstrations, verified continuation rollouts, or online reference models. On 42--105 loop-onset fork tokens, \LoopEdit{} caps the copy token while preserving exact probability ratios among all other candidates; on normal traces, it anchors the full-vocabulary distribution via an exact offline KL cache under a frozen output head. Dissolving the repetition attractor lets models reroute and solve the problem on their own. On \texttt{Qwen3-8B}, \LoopEdit{} cuts diagnostic periodic loops by 79.5\% and raises five-benchmark $T=0$ macro accuracy by 4.0 percentage points while maintaining $T=1.0$ performance and improving zero-shot out-of-distribution generalization. On \texttt{Qwen3.5-35B-A3B}, updating only the 2.92\% linear-attention projection parameters cuts periodic loops by 90.7\% and raises pooled accuracy by 6.3 percentage points. Composing \LoopEdit{} sequentially on top of static compression (\StratEdit{}) eliminates both loops and non-loop overthinking: on the 35B model, $\text{\StratEdit}(0.75) \seqarrow \text{\LoopEdit}$ lowers total truncation from 16.7\% to 2.8\%, shortens mean output by 41.5\%, and lifts pooled accuracy by 7.6 percentage points to 86.1\%, while keeping zero loops and large length reductions under low-temperature multi-sample decoding.
\end{abstract}

\section{Introduction}
\label{sec:intro}

\begin{figure}[t]
  \centering
  \includegraphics[width=\linewidth]{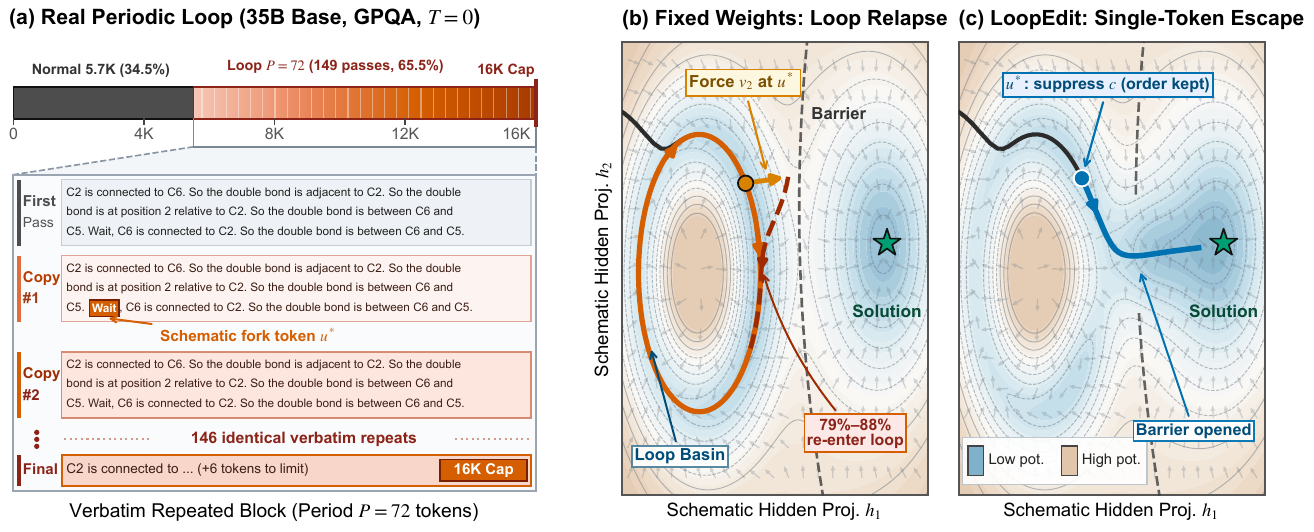}
  \caption{\textbf{Measured periodic loop, attractor phase portraits, and \LoopEdit{} single-token intervention.}
  (a)~Real $T=0$ periodic loop from native \texttt{Qwen3.5-35B-A3B} on a GPQA-Diamond organic chemistry problem: after 5,650 normal tokens, a 72-token passage repeats 149 times until the 16K cap (and locks up identically under 32K). The highlighted token \texttt{Wait} in Copy~\#1 illustrates a fork point $u^*$; both \LoopEdit{} and sequential editing break this loop and solve the problem.
  (b)~Schematic fixed-weight hidden-state portrait: the loop occupies a deep basin separated by a barrier, so forcing the runner-up $v_2$ at $u^*$ sends 79\%--88\% of trajectories back into a periodic cycle.
  (c)~\LoopEdit{} suppresses only the copy token $c$ at $u^*$ while keeping relative odds among all other candidates intact, opening a weight-level escape path.}
  \label{fig:attractor}
\end{figure}

Long chain-of-thought (CoT) models trained via reinforcement learning with verifiable rewards (RLVR) have advanced mathematical and scientific reasoning \citep{deepseek2025r1,kimi2025k15,shao2024deepseekmath,yang2025qwen3}, yet context-budget exhaustion remains a major failure mode in long-horizon generation \citep{chen2024overthinking,sui2025stop,yeo2025demystifying}. Across decoding temperatures, truncated outputs split into two independent failure regimes:
\begin{itemize}
  \item \textbf{Non-loop overthinking} dominates under $T=1.0$ sampling. The model keeps second-guessing and re-verifying a derived answer without closing its thinking block \citep{chen2024overthinking,gandhi2025cognitive,lin2026stratedit}.
  \item \textbf{Periodic repetition loops} erupt under standard $T=0$ greedy or low-temperature decoding. Once derivation stalls, the model repeats a fixed passage verbatim until exhausting the budget (Figure~\ref{fig:attractor}(a)). On \texttt{Qwen3-0.6B}, the periodic loop rate on MATH-1024 jumps from 0\% at $T=1.0$ to 10.6\%--14.6\% at $T=0$; on \texttt{Qwen3.5-35B-A3B} under 32K budgets, $T=0$ periodic loops rise to $2.1\times$--$5.3\times$ their $T=0.6$ rate, accounting for nearly half of all truncations alongside non-loop overthinking.
\end{itemize}

Why do RLVR models rarely loop at $T=1.0$ yet lock into cycles at $T=0$? Beyond autoregressive copying feedback and finite-capacity recurrent-state drift \citep{holtzman2020degeneration,olsson2022induction,weng2026lost}, this pattern reflects a structural mismatch between stochastic exploration during training and outcome-level credit assignment. RLVR methods such as GRPO \citep{shao2024deepseekmath} sample trajectories at $T=1.0$ and assign a uniform reward to every token from final answer correctness alone. When a derivation stalls and starts copying mid-trace, high-temperature sampling noise often nudges it out of the loop after a few steps; if the trajectory subsequently recovers and solves the problem, the outcome reward spreads positive gradient back across the preceding repetition prefix, reinforcing verbatim copying upon stalling. Per-step sampling noise hides this habit at $T=1.0$, while deterministic $T=0$ or low-temperature serving removes that escape noise and exposes long-tail periodic loops. Because the two truncation regimes stem from different mechanisms, fixing one leaves the other intact.

Existing decoding heuristics and sequence-level fine-tuning fail to cure periodic loops. Fixed-weight swap probes across three model scales (Table~\ref{tab:swap}, Figure~\ref{fig:attractor}(b)) show that even intervening at the single most uncertain fork $u^*$ in Copy~\#1 and forcing the top non-copy runner-up $v_2$ sends 79\%--88\% of trajectories back into a periodic cycle. One extra repetition pass widens the minimum logit margin by $2.5\times$. Single-step token swapping rescues at most 4.5\% of loops across all three scales, and 0\% on 35B. Global repetition penalties suppress verbatim copying mechanically, but also penalize legitimate reuse of mathematical symbols and variables \citep{holtzman2020degeneration,welleck2020unlikelihood}. Alternatively, supervised fine-tuning on human pivot phrases paired with full correct continuations (Full-Escape SFT) contracts output entropy and narrows exploration on stronger reasoners \citep{chu2025sft,shenfeld2025razor}: on \texttt{Qwen3-8B}, Full-Escape SFT drops competition math accuracy by 6.0 percentage points (pp) and zero-shot out-of-distribution (OOD) logic accuracy by 7.6\,pp.

When a reasoning model enters a periodic loop, has it exhausted its problem-solving capacity, or is a valid solution path trapped inside a local repetition basin? If we edit weights solely at the single fork token where copying begins, without ever demonstrating how to continue, can the model escape and solve the problem on its own?

\begin{figure}[t]
  \centering
  \includegraphics[width=\linewidth]{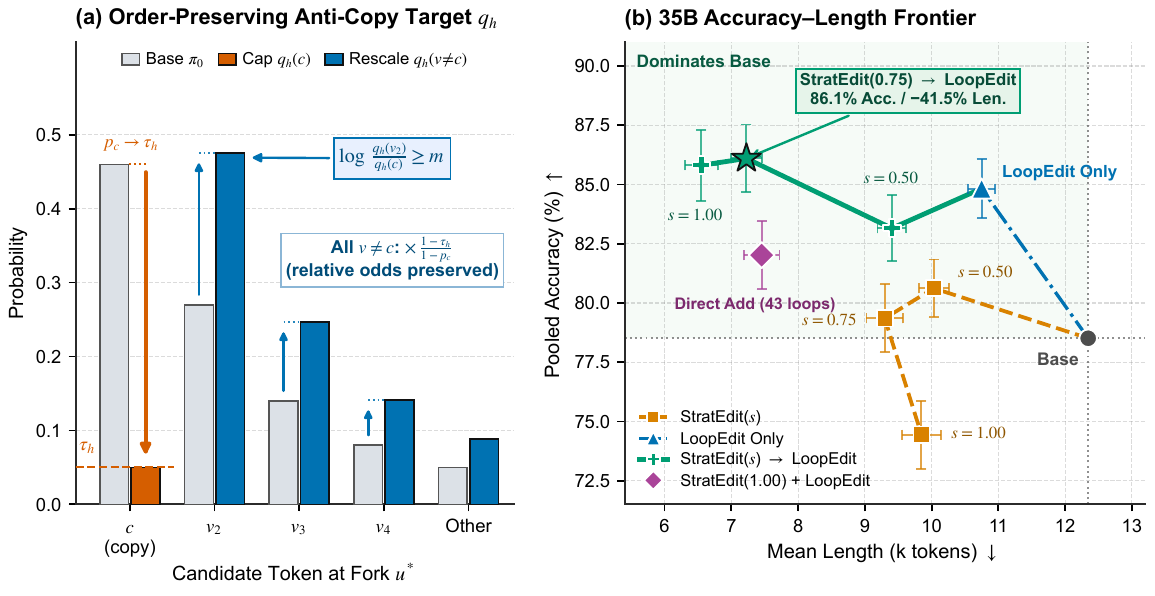}
  \caption{\textbf{\LoopEdit{} order-preserving anti-copy target and \texttt{Qwen3.5-35B-A3B} accuracy--length frontier.}
  (a)~KL-minimal order-preserving anti-copy target $q_h$ at a single fork token $u^*$ (Proposition~\ref{prop:anticopy}): only the copy token $c$ is capped to $\tau_h$, while all non-copy candidates $v \neq c$ scale uniformly by $(1-\tau_h)/(1-p_c)$, preserving exact relative odds and guaranteeing that the runner-up $v_2$ leads $c$ by at least $m$ nats.
  (b)~Pooled accuracy versus mean length across four main 35B evaluations (error bars show 514-cluster paired bootstrap SEs relative to Base): standalone $\text{\StratEdit}(s)$ forms an inverted-U curve, offline weight addition retains 43 loops, and sequential editing advances to the upper-left frontier.}
  \label{fig:overview}
\end{figure}

\textbf{\LoopEdit{}} shows that it can (Figures~\ref{fig:attractor}(c) and~\ref{fig:overview}(a)). From early repetition passes of unlabeled training loops, \LoopEdit{} locates the lowest-margin fork points and edits the target distribution at that single token alone, capping the copied token while scaling all remaining candidates proportionally to preserve their exact relative odds. On correctly solved traces, a full-vocabulary forward KL anchor locks in normal reasoning. Under a frozen linear output head, exact KL over vocabularies up to 248K compresses offline into a single hidden-dimension vector inner product, eliminating the reference model from training memory. Cross-scale experiments reveal two clear principles:
\begin{enumerate}
  \item \textbf{Autonomous loop recovery crosses a scale threshold.} On \texttt{Qwen3-0.6B}, zero-shot OOD logic still trails Full-Escape SFT's explicit continuations. By \texttt{Qwen3-8B}, models need neither external demonstrations nor thousands of verified continuation rollouts to search for winning escape tokens: zero-rollout \LoopEdit{} improves every $T=0$ benchmark and delivers strong gains even when trained solely on stubborn loops where 15 fixed-weight swaps failed.
  \item \textbf{Linear-attention projections alone suffice in hybrid architectures.} In \texttt{Qwen3.5-35B-A3B} \citep{qwen2026qwen35}, 30 GatedDeltaNet (GDN) linear-attention layers \citep{yang2025gdn} interleave with 10 full-attention layers and sparse Mixture-of-Experts (MoE) blocks. Fixed-capacity GDN recurrent states readily lock into periodic orbits when reasoning stalls \citep{dao2024mamba2,weng2026lost}. Updating only the GDN projection matrices (2.92\% of total parameters) removes over 90\% of loops while cutting clean-item regressions nearly in half compared with also unfreezing full attention and shared experts.
\end{enumerate}

Removing periodic loops leaves non-loop overthinking unresolved. We therefore pair \LoopEdit{} with static CoT compression via \textbf{\StratEdit{}} \citep{lin2026stratedit}, which extracts length directions from the empirical Fisher principal subspace \citep{lin2026steepest} and trims redundant verification by modifying under 0.25\% of weights at step size $s \in (0, 1]$. Trimming reflective buffers, however, uncovers latent repetition attractors earlier, creating an inverted-U accuracy curve as $s$ increases (Figure~\ref{fig:overview}(b)).

Adding the independently computed compression and loop-editing deltas offline ($\text{\StratEdit}(1.00) + \text{\LoopEdit}$ \citep{ilharco2023task}) fails to resolve this tension: despite sitting nearly perpendicular in parameter space, their sum leaves 43 periodic loops. Common-prefix output-space measurements show why: in deep nonlinear networks, parameter orthogonality does not imply functional independence \citep{ortiz2023tangent}. Compression shifts hidden states across 40 layers, misaligning the loop patch computed on base activations. Single-round on-policy \textbf{sequential editing}, $\text{\StratEdit}(s) \seqarrow \text{\LoopEdit}$, samples trajectories directly from the compressed checkpoint and runs one \LoopEdit{} pass on the loops it exposes, counter-steering against compression-induced looping to reach the high-accuracy, short-chain frontier (Figure~\ref{fig:overview}(b)).

Our main contributions are:
\begin{enumerate}
  \item \textbf{Single-token weight editing (\LoopEdit{}).} We establish that low-temperature periodic loops are weight-locked attractors, derive the unique KL-minimal order-preserving anti-copy target (Proposition~\ref{prop:anticopy}) and an exact reference-free frozen-head KL cache (Proposition~\ref{prop:cached_kl}), and show that editing 42--105 isolated fork tokens dissolves loops and unlocks autonomous recovery on 8B and 35B models.
  \item \textbf{Sequential editing for dual truncation control.} We characterize how CoT compression removes overthinking while uncovering latent loops, and show that $\text{\StratEdit}(0.75) \seqarrow \text{\LoopEdit}$ lowers 35B total truncation from 16.7\% to 2.8\%, cuts mean length by 41.5\%, and raises pooled accuracy by 7.6\,pp to 86.1\%.
  \item \textbf{Output-space geometry of orthogonal weight edits.} Across 117K common-prefix tokens on a 35B model, $89.98^\circ$-orthogonal weight deltas still generate a 50.8\% nonlinear logit cross-residual across 40 layers, explaining why offline weight addition degrades and how sequential editing counter-steers along a fresh direction ($88.2^\circ$ from the base loop edit and $78.6^\circ$ off the span of both base edits, with 96.1\% out-of-plane energy).
\end{enumerate}

\section{Method: \LoopEdit{} and Sequential Composition}
\label{sec:method}

We formalize periodic loop detection and fork localization (\S\ref{sec:method_detect}), derive the single-token order-preserving anti-copy target (\S\ref{sec:method_target}) and exact frozen-head cached KL objective (\S\ref{sec:method_kl}), and describe hybrid-architecture localization and sequential composition (\S\ref{sec:method_seq}). Full proofs and implementation details appear in Appendix~\ref{app:details}.

\subsection{Loop Detection and Fork-Token Localization}
\label{sec:method_detect}

\paragraph{Separating the two truncation regimes.}
Whenever a generated sequence hits the context cap $\Lmax$ without normal termination (closing \closethink{} and emitting a stop token in thinking mode, or emitting a stop token directly in non-thinking mode), we test its tail for verbatim periodicity. If the final tokens form three consecutive identical blocks of minimum period $P \in [2, P_{\max}]$ whose maximal periodic suffix spans at least 128 tokens (formal criterion in Appendix~\ref{app:loop_def}), we classify the trace as a \textbf{periodic repetition loop}; all remaining budget-exhausted incomplete outputs are classified as \textbf{non-loop overthinking truncations}. Within the periodic suffix, we call the first complete block of length $P$ the \emph{first pass} and subsequent verbatim repeats \emph{Copy~\#1}, \emph{Copy~\#2}, and so on.

\paragraph{Locating the most uncertain fork token.}
When a $T=0$ greedy trace enters Copy~\#1, model confidence varies sharply across positions in the copied block. Let $h_u$ denote the context prefix preceding position $u$ and $z_0(\cdot \mid h_u)$ the logits of the starting model $\pi_0$. For the greedy copy token $c = \arg\max_v \pi_0(v \mid h_u)$ and strongest non-copy alternative $v_2 = \arg\max_{v \neq c} \pi_0(v \mid h_u)$, the logit margin is
\begin{equation*}
  \delta_u = z_0(c \mid h_u) - z_0(v_2 \mid h_u) \ge 0.
\end{equation*}
Smaller $\delta_u$ signals stronger competition between copying and branching away; the position $u^*$ minimizing $\delta_u$ in Copy~\#1 marks the critical fork token (Figure~\ref{fig:attractor}(a)). We use these low-margin forks in two roles:
\begin{itemize}
  \item \textbf{Fixed-weight swap probes} (mechanistic diagnosis): with weights frozen, we replace $c$ with $v_2$ at $u^*$ and resume greedy decoding to measure rescue and relapse rates. To probe the upper limit of decoding-time token swaps, we also test an up-to-15-try search over ranks 2--4 at the five lowest-margin positions in Copy~\#1.
  \item \textbf{\LoopEdit{} site selection} (training): without continuation rollouts or answer labels, \LoopEdit{} extracts the 1--3 lowest-margin fork pairs $(h, c)$ directly from early repetition passes of each training loop to form $\Dedit$ (Table~\ref{tab:hparams}).
\end{itemize}

\subsection{Order-Preserving Anti-Copy Target at a Single Fork Token}
\label{sec:method_target}

Given a fork prefix $h \in \Dedit$ and its copy token $c$, we construct a target distribution $q_h$ at that single position. A supervised alternative runs counterfactual continuations, verifies answers against ground truth, and boosts one winning escape token (Target-Edit). Beyond its heavy rollout cost, promoting a single escape token distorts the relative probabilities of all remaining candidates.

\LoopEdit{} uses a minimal intervention instead: it caps only the copy token $c$ and rescales all other tokens proportionally, preserving their relative odds exactly (Figure~\ref{fig:overview}(a)). Let $p_c = \pi_0(c \mid h)$ and $p_{v_2} = \pi_0(v_2 \mid h)$. The target uses a single core cap $\tau \in (0, 0.5)$ (fixed at $\tau = 0.05$ throughout), paired with two simple guards against unusually flat distributions: the copy probability is at least halved ($q(c) \le 0.5\,p_c$) and the runner-up $v_2$ leads $c$ by at least $m > 0$ nats ($\log(q(v_2)/q(c)) \ge m$). Combining these gives the adaptive cap
\begin{equation}
  \tau_h = \min\!\left(\tau,\;\; 0.5\,p_c,\;\; \frac{p_{v_2}}{e^m(1 - p_c) + p_{v_2}}\right).
  \label{eq:tau_h}
\end{equation}
At most fork points $\tau_h = 0.05$; the guards tighten $\tau_h$ automatically whenever the starting distribution is flat so that $v_2$ overtakes $c$. Minimizing the reverse KL divergence $\KL\big(q \,\|\, \pi_0(\cdot \mid h)\big)$ over the feasible set $\mathcal{Q}_h = \{q \in \Delta^{|V|-1} : q(c) \le \tau_h\}$ yields a unique closed-form I-projection (proof in Appendix~\ref{app:proof_prop1}):

\begin{proposition}[KL-Minimal Order-Preserving Anti-Copy Distribution]
\label{prop:anticopy}
For any strictly positive distribution $\pi_0(\cdot \mid h)$ over a finite vocabulary $|V| \ge 2$, $\tau \in (0, 0.5)$, and $m > 0$, the problem $\min_{q \in \mathcal{Q}_h} \KL\big(q \,\|\, \pi_0(\cdot \mid h)\big)$ admits the unique global minimizer
\begin{equation}
  q_h(v) =
  \begin{cases}
    \tau_h, & v = c, \\[4pt]
    \pi_0(v \mid h)\cdot \dfrac{1 - \tau_h}{1 - p_c}, & v \neq c.
  \end{cases}
  \label{eq:qh}
\end{equation}
This distribution guarantees: (i) the copy probability is at least halved, $q_h(c) \le 0.5\,p_c$; (ii) the top alternative leads the copy token by at least $m$ nats, $\log(q_h(v_2)/q_h(c)) \ge m$; and (iii) relative odds between any two non-copy tokens $v_a, v_b \neq c$ are preserved exactly, $q_h(v_a)/q_h(v_b) = \mbox{$\pi_0(v_a \mid h)$}/\mbox{$\pi_0(v_b \mid h)$}$.
\end{proposition}

\paragraph{Relation to single-token unlikelihood.}
Writing $r_h$ and $r_\theta$ for the non-copy conditional distributions of $\pi_0$ and $\pi_\theta$ at prefix $h$, the chain rule for KL splits the fork objective into two exact terms:
\begin{equation}
  \KL\!\big(q_h \,\|\, \pi_\theta(\cdot \mid h)\big)
  = \KL\!\big(\mathrm{Bern}(\tau_h) \,\|\, \mathrm{Bern}(\pi_\theta(c \mid h))\big)
  + (1 - \tau_h)\,\KL\!\big(r_h \,\|\, r_\theta\big).
  \label{eq:kl_decomp}
\end{equation}
The first term drives the copy probability toward the finite cap $\tau_h$, while the second anchors the relative odds among all non-copy candidates during multi-step updates. At initialization ($\theta = \theta_0$), the second term has zero first-order gradient, so the step-0 logit gradient $(p_c - \tau_h)(e_c - r_h)$ matches initial-weight single-token unlikelihood $(1 - \tau_h/p_c)\,[-\log(1 - \pi_\theta(c \mid h))]$. Over multi-step training, the finite cap and ratio anchor curb distribution drift (\S\ref{sec:8b_results}) and keep both edit and anchor losses unified under Proposition~\ref{prop:cached_kl}.

Editing only dozens of isolated fork tokens generalizes to unseen problems because the clean-trace KL anchor introduced next prevents memorizing individual prefixes: under strong global anchoring, updates preferentially attenuate shared weight circuits responsible for verbatim copying across tasks.

\subsection{Preserving Normal Reasoning via Frozen-Head Offline Cached KL}
\label{sec:method_kl}

Because $\Dedit$ contains only dozens to roughly a hundred isolated tokens, unconstrained fine-tuning risks drifting representations and hurting previously solved problems \citep{fang2025alphaedit,meng2022locating}. We pair $\Dedit$ with a clean anchor set $\Dclean$ spanning all response-token prefixes of correctly solved traces from $\pi_0$, optimizing
\begin{equation}
  \mathcal{L}(\theta)
  = \E_{h \in \Dedit}\!\left[\KL\!\big(q_h \,\|\, \pi_\theta(\cdot \mid h)\big)\right]
  + \beta \cdot \E_{h \in \Dclean}\!\left[\KL\!\big(\pi_0(\cdot \mid h) \,\|\, \pi_\theta(\cdot \mid h)\big)\right].
  \label{eq:loss}
\end{equation}
Each step pairs a mini-batch of fork tokens with a mini-batch of full clean traces (batching details in Appendix~\ref{app:hparams}). Replacing the second term with one-hot cross-entropy would collapse multi-branch uncertainty on normal traces and shrink output entropy; full-vocabulary forward KL preserves the entire reference distribution.

At vocabularies around $|V| \approx 2.48 \times 10^5$, running an online reference model doubles memory and forward compute, saving full distributions to disk requires hundreds of gigabytes, and top-$k$ truncation introduces tail bias. Freezing the linear output projection $W \in \R^{|V| \times d}$ avoids all three bottlenecks: expanding the KL shows that $q$ couples with the final hidden state $x_\theta(h) \in \R^d$ solely through the expected vocabulary embedding $g_q = W^\top q \in \R^d$ (proof in Appendix~\ref{app:proof_prop2}):

\begin{proposition}[Exact Cached KL under a Frozen Output Head]
\label{prop:cached_kl}
When the output head $W \in \R^{|V| \times d}$ is frozen and logits satisfy $z_\theta(h) = W x_\theta(h)$, the full-vocabulary forward KL from any target distribution $q \in \Delta^{|V|-1}$ to $\pi_\theta(\cdot \mid h)$ and its gradient with respect to $x_\theta = x_\theta(h)$ depend on $q$ exclusively through $g_q = W^\top q$ and the scalar entropy $H(q) = -\sum_{v \in V} q(v)\log q(v)$:
\begin{equation}
\begin{aligned}
  \KL\!\big(q \,\|\, \pi_\theta(\cdot \mid h)\big)
  &= \log \sum_{v \in V} \exp\!\big(W_v^\top x_\theta\big) - \langle x_\theta,\, g_q \rangle - H(q), \\
  \nabla_{x_\theta}\KL\!\big(q \,\|\, \pi_\theta(\cdot \mid h)\big)
  &= W^\top \pi_\theta(\cdot \mid h) - g_q.
\end{aligned}
\label{eq:cached_kl}
\end{equation}
\end{proposition}

Equation~\eqref{eq:cached_kl} applies uniformly to both fork sites ($q = q_h$) and clean anchor tokens ($q = \pi_0(\cdot \mid h)$). Across our 0.6B, 8B, and 35B models, $|V|/d$ reaches $148\times$, $37\times$, and $121\times$. Precomputing one $d$-dimensional vector $g_q$ per token compresses KL storage by $37\times$--$148\times$, removes the reference model from training memory, and gives an identically zero clean-anchor gradient at initialization with no tail truncation error.

\subsection{Hybrid-Architecture Localization and Sequential Editing}
\label{sec:method_seq}

\paragraph{Targeting GDN linear-attention projections on 35B MoE.}
\texttt{Qwen3.5-35B-A3B} comprises 40 layers (34.66B language parameters) interleaving 30 GDN linear-attention layers \citep{yang2025gdn} and 10 full-attention layers in a 3:1 ratio, each paired with 256 routed experts and 1 shared expert \citep{qwen2026qwen35}. Routed experts store domain knowledge \citep{lin2026stratedit} and full attention provides exact KV retrieval, whereas the 30 GDN layers compress history into a fixed-dimensional recurrent matrix state $S_t = \alpha_t S_{t-1}(I - \beta_t k_t k_t^\top) + \beta_t v_t k_t^\top$ \citep{dao2024mamba2,yang2025gdn}. When reasoning stalls, this fixed-capacity recurrence readily settles into a periodic fixed point \citep{weng2026lost}. We therefore unfreeze only the 30 GDN projection matrices (2.92\% of parameters) and freeze the remaining 97.08\% (module ablation in Table~\ref{tab:35b_mod}).

\paragraph{Sequential composition: \bseqedit{$\bm{s}$}.}
To eliminate non-loop overthinking alongside periodic loops, we compose \LoopEdit{} with static CoT compression via \StratEdit{} \citep{lin2026stratedit}. Simply adding independently computed compression and loop-editing deltas on top of base weights, $\text{\StratEdit}(1.00) + \text{\LoopEdit}$ \citep{ilharco2023task}, misaligns the two edits because compression shifts hidden states across 40 layers (\S\ref{sec:geometry}). We instead run single-round on-policy sequential editing, $\text{\StratEdit}(s) \seqarrow \text{\LoopEdit}$:
\begin{enumerate}
  \item Initialize from the compressed checkpoint $\theta_{\mathrm{SE}(s)}$.
  \item Sample trajectories directly from $\theta_{\mathrm{SE}(s)}$ to harvest the periodic loop forks it exposes along with its concise correctly solved traces.
  \item Build the offline cached KL anchor in Equation~\eqref{eq:loss} from $\theta_{\mathrm{SE}(s)}$ to lock in conciseness, and run one \LoopEdit{} pass on the 2.92\% GDN projections.
\end{enumerate}

\section{Experimental Setup}
\label{sec:setup}

\paragraph{Models, leak-free data, and lightweight training.}
We evaluate three model scales across two architecture families: self-trained GRPO long-CoT dense models \texttt{Qwen3-0.6B} (two seeds) and \texttt{Qwen3-8B} \citep{yang2025qwen3}, and the official hybrid-attention MoE reasoning model \texttt{Qwen3.5-35B-A3B} \citep{qwen2026qwen35}. Every loop-harvesting and clean-anchor pool is strictly deduplicated with zero overlap against all downstream benchmarks. Across all main experiments, \LoopEdit{} uses a compact, consistent recipe: 42--105 fork tokens, 160--201 clean anchor traces, 32--60 optimizer steps, fixed $\tau = 0.05$, and $\beta \in \{12, 15\}$ (full settings in Table~\ref{tab:hparams}). Training is lightweight: 60 steps on \texttt{Qwen3-8B} take roughly 5.5 minutes; on \texttt{Qwen3.5-35B-A3B}, layer-by-layer streaming of frozen experts on a single 8-NPU Ascend 910B3 server completes cached-KL loading, training, and weight export in 21--30 minutes (Appendix~\ref{app:system}).

\paragraph{Benchmarks and statistical protocol.}
All evaluations run on vLLM \citep{kwon2023vllm} with repetition penalties disabled (sampling settings in Appendix~\ref{app:hparams}):
\begin{itemize}
  \item \textbf{\texttt{Qwen3-8B}:} The 8K main suite covers five benchmarks totaling 2,705 problems: MATH-512 \citep{hendrycks2021math}, Olympiad-581 \citep{he2024olympiadbench}, AIME/AMC-100, Knights \& Knaves (512 items) \citep{xie2025kk}, and zero-shot OOD logic BBH-1000 \citep{suzgun2023bbh}, evaluated at $T=0$ greedy and $T=1.0$ sampling (Table~\ref{tab:8b_main}). A 350-item full-token diagnostic set (AIME/AMC-100 plus 250 BBH-Logic items) supports exact loop accounting and controlled ablations (Table~\ref{tab:8b_ablation}).
  \item \textbf{\texttt{Qwen3.5-35B-A3B}:} The main suite spans four settings: GPQA-Diamond \citep{rein2024gpqa} (198 items, 32K) at $T=0$ and $T=0.6$, AIME 2024+2025 (60 items, 32K) at $T=0$, and MMLU-256 \citep{hendrycks2021mmlu} (256 items, 8K) at $T=0$, totaling \textbf{514 unique problems and 712 traces}. We report four-setting macro averages and 712-trace pooled metrics, with 95\% confidence intervals and $p$-values from a 10,000-replicate stratified cluster paired bootstrap over the 514 unique questions \citep{efron1993bootstrap}. We also run low-temperature multi-sample decoding on AIME 2024+2025 ($T=0.6$, 4 rollouts/problem, 240 traces/model), reporting Mean@4 and Pass@4.
\end{itemize}
Scoring follows each model's decoding mode: on thinking-mode 35B evaluations, answers are extracted after \closethink{}, and any truncated response that fails to finish within the budget is marked incorrect; non-thinking 0.6B and 8B answers are extracted from the full response. Single-benchmark paired comparisons use two-sided exact McNemar tests.

\section{Cross-Scale Analysis of Single-Token Anti-Copy Editing}
\label{sec:cross_scale}

\subsection{Fixed-Weight Swaps Cannot Escape Loop Attractors}
\label{sec:swap_probes}

\begin{figure}[t]
  \centering
  \includegraphics[width=\linewidth]{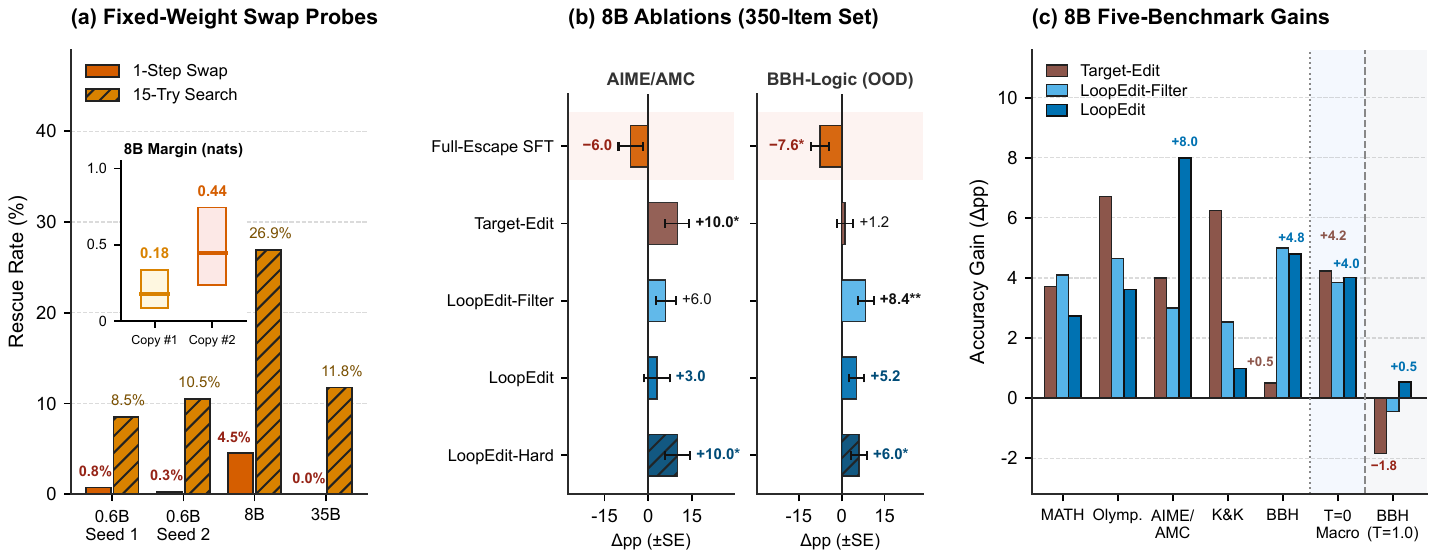}
  \caption{\textbf{Cross-scale fixed-weight swap probes and \texttt{Qwen3-8B} ablations and multi-benchmark results.}
  (a)~Fixed-weight rescue rates across three scales: single-step swaps never exceed 4.5\%, and 15-try search rescues only 11.8\% on 35B; the inset quartile plot shows that the median minimum logit margin on 8B widens $2.5\times$ by Copy~\#2.
  (b)~\texttt{Qwen3-8B} paired accuracy gains ($\pm$SE) in the standalone 350-item diagnostic run ($^*p<0.05$, $^{**}p<0.01$, two-sided exact McNemar vs.\ Base; Table~\ref{tab:8b_ablation}): Full-Escape SFT degrades both tasks, whereas zero-filter \LoopEdit{} and stubborn-loop \LoopEdit{}-Hard yield consistent gains.
  (c)~\texttt{Qwen3-8B} full five-benchmark suite gains (Table~\ref{tab:8b_main}): \LoopEdit{} lifts all five $T=0$ benchmarks and outperforms single-target Target-Edit on zero-shot OOD BBH at both temperatures.}
  \label{fig:cross_scale}
\end{figure}

We first test whether forcing an alternative token at loop onset without changing weights can break a periodic cycle (Table~\ref{tab:swap}, Figure~\ref{fig:cross_scale}(a)).

Across three models spanning nearly a $60\times$ parameter range, the lowest-margin fork $u^*$ in Copy~\#1 shows genuine token competition: the median logit margin between the greedy copy token and runner-up $v_2$ is only 0.125--0.223\,nats. Yet with weights fixed, forcibly substituting $v_2$ at $u^*$ sends 78.6\%--87.7\% of trajectories back into a periodic cycle. Single-step rescue rates stay at or below 4.5\% across all scales, dropping to \textbf{0.0\% (0/14)} on \texttt{Qwen3.5-35B-A3B}.

\begin{table}[t]
  \centering
  \caption{\textbf{Cross-scale fixed-weight swap probe results.} Loops are collected via $T=0$ greedy decoding on deduplicated math training pools. Parentheses in the single-step column report rescued over valid single-step sites (Appendix~\ref{app:hparams}); rescue requires normal termination and a correct answer.}
  \label{tab:swap}
  \footnotesize
  \setlength{\tabcolsep}{4pt}
  \begin{tabular}{@{}lrrrrr@{}}
    \toprule
    Base Model & Probed & Copy~\#1 Margin & 1-Step Rescue $\uparrow$ & Relapse Rate $\downarrow$ & 15-Try Rescue $\uparrow$ \\
     & Loops & Median (nats) & (\%) & (\%) & (\%) \\
    \midrule
    \texttt{Qwen3-0.6B} (Seed 1 / 2) & 434 / 390 & 0.125 / 0.125 & 0.8 (3/399) / 0.3 (1/338) & 87.7 / 81.4 & 8.5 / 10.5 \\
    \texttt{Qwen3-8B} (8K RLVR) & 208 & 0.176 & 4.5 (9/199) & 86.9 & 26.9 (56/208) \\
    \texttt{Qwen3.5-35B-A3B} (MoE) & 17 & 0.223 & \textbf{0.0 (0/14)} & 78.6 & 11.8 (2/17) \\
    \bottomrule
  \end{tabular}
\end{table}

The inset in Figure~\ref{fig:cross_scale}(a) shows why trajectories relapse so quickly. Across the 208 \texttt{Qwen3-8B} loops, the median minimum margin starts at 0.176\,nats in Copy~\#1 and widens $2.5\times$ to 0.44\,nats in Copy~\#2: each verbatim cycle deepens the attractor basin. Even an exhaustive 15-try search rescues only 2 of 17 loops on 35B. Decoding-time single-token swaps fail to reliably escape these basins; resolving them cleanly calls for reshaping the attractor directly in weight space.

\subsection{Zero-Filter Order-Preserving Editing Matches Supervised Target Selection}
\label{sec:8b_results}

Cross-scale editing reveals a sharp capability threshold. On \texttt{Qwen3-0.6B}, \LoopEdit{} cuts MATH loops from 10.6\%--12.9\% down to 1.4\%--3.1\% and raises accuracy by 1.8--3.1\,pp across Seed-1 MATH-512 and Seed-2 MATH-1024 (Table~\ref{tab:06b}), yet zero-shot OOD BBH-Logic (46.8\%--50.4\%) still trails Full-Escape SFT's explicit continuations by roughly 10\,pp. By \texttt{Qwen3-8B}, external continuation demonstrations become unnecessary.

At that scale, a sharper design question arises: must we still spend thousands of verified continuation rollouts to promote one winning escape token (Target-Edit), or does zero-rollout order-preserving copy suppression suffice? To separate loop filtering from single-target promotion, we also evaluate LoopEdit-Filter, which pays the same 3,078-rollout filtering cost to retain only rescuable loops while applying the order-preserving anti-copy target (Table~\ref{tab:8b_main}).

\begin{table}[t]
  \centering
  \caption{\textbf{Zero-filter \LoopEdit{} versus rollout-filtered baselines on \texttt{Qwen3-8B} across five benchmarks (8K context, 2,705 items).} Target-Edit and LoopEdit-Filter execute 3,078 rollouts across 208 training loops to extract 105 verified escape sites (harvested across the 56 loops rescued by 15-try search); zero-filter \LoopEdit{} uses the same 105-site budget. $T=1.0$ columns report Mean@8 on MATH-512 and AIME/AMC-100, and Mean@4 on the other three benchmarks.}
  \label{tab:8b_main}
  \footnotesize
  \setlength{\tabcolsep}{4pt}
  \begin{tabular}{@{}lcccc@{}}
    \toprule
    Cost, Drift, and Benchmark & Base & Target-Edit & LoopEdit-Filter & \textbf{\LoopEdit{} (Ours)} \\
     & $T=0$ / $T=1.0$ & $T=0$ / $T=1.0$ & $T=0$ / $T=1.0$ & $T=0$ / $T=1.0$ \\
    \midrule
    Fork Rollout Cost & -- & 3,078 + Verifier & 3,078 + Verifier & \textbf{0 (No Rollouts)} \\
    Held-out Forward KL $\downarrow$ & 0 & 0.00112 & 0.00051 & \textbf{0.00034} \\
    \midrule
    MATH-512 & 85.55 / 89.38 & 89.26 / 89.31 & \textbf{89.65} / 89.48 & 88.28 / \textbf{89.70} \\
    Olympiad-581 & 58.69 / 64.50 & \textbf{65.40} / \textbf{66.22} & 63.34 / 65.19 & 62.31 / 64.72 \\
    AIME/AMC-100 & 54.00 / 55.88 & 58.00 / \textbf{59.13} & 57.00 / 56.50 & \textbf{62.00} / 58.25 \\
    Knights \& Knaves (512) & 81.25 / 81.35 & \textbf{87.50} / \textbf{82.03} & 83.79 / 81.88 & 82.23 / 80.32 \\
    Zero-Shot OOD BBH-1000 & 84.40 / 81.67 & 84.90 / 79.83 & \textbf{89.40} / 81.22 & 89.20 / \textbf{82.20} \\
    \midrule
    \textbf{Five-Benchmark Macro Avg $\uparrow$} & 72.78 / 74.56 & \textbf{77.01} / \textbf{75.30} & 76.64 / 74.85 & 76.80 / 75.04 \\
    \bottomrule
  \end{tabular}
\end{table}

Table~\ref{tab:8b_main} and Figure~\ref{fig:cross_scale}(c) show three advantages of zero-filter order-preserving editing. First, it scales without rollout search: building Target-Edit on 8B requires 3,078 long rollouts and discards over 70\% of loops where 15 swaps fail; on 35B, 15-try search rescues only 2 of 17 loops (Table~\ref{tab:swap}), making rollout filtering infeasible, whereas \LoopEdit{} applies directly at any scale with zero fork rollouts. Second, at zero search cost \LoopEdit{} lifts all five $T=0$ benchmarks to a \textbf{76.8\%} macro average ($+4.0$\,pp over Base), within 0.2\,pp of Target-Edit and ahead of rollout-filtered LoopEdit-Filter at both temperatures, while trimming mean output length across all 2,705 items by 5.7\%. Third, avoiding single-token promotion keeps distribution drift low and protects OOD generalization: boosting one chosen token inflates Target-Edit's held-out KL to $3.3\times$ that of \LoopEdit{} and leaves Target-Edit behind \LoopEdit{} on zero-shot OOD BBH-1000 by 4.3\,pp at $T=0$ and 2.4\,pp at $T=1.0$ (below Base at $T=1.0$).

On the standalone 350-item full-token diagnostic run (Table~\ref{tab:8b_ablation}, Figure~\ref{fig:cross_scale}(b); paired separately from Table~\ref{tab:8b_main}'s multi-benchmark harness), \LoopEdit{} cuts periodic loops from 39 to 8 ($\bm{-79.5\%}$). Full-Escape SFT is the only variant that contracts output entropy ($-4.2\%$ relative to Base, with nearly $7\times$ the KL drift of \LoopEdit{}): token-level fitting of 49 external continuations narrows exploration \citep{chu2025sft} and degrades both tasks. \LoopEdit{} also does not rely on harvesting easy-to-rescue training loops. Trained solely on 105 stubborn forks where 15 fixed-weight swaps failed, LoopEdit-Hard attains the lowest held-out KL ($0.00028$) and delivers significant gains of $+10.0$\,pp on AIME/AMC-100 and $+6.0$\,pp on BBH-Logic ($p < 0.05$). Whereas models rarely locate their own reasoning errors unassisted \citep{huang2024selfcorrect}, dissolving the copying attractor effectively marks the stall point \citep{tyen2024selfcorrect} and activates the model's latent ability to branch and recompute.

\begin{table}[tb]
  \centering
  \caption{\textbf{Supervision and site-selection ablations on \texttt{Qwen3-8B} (350-item diagnostic set, $T=0$, 8K).} Stars mark two-sided exact McNemar significance versus Base ($^*p<0.05$, $^{**}p<0.01$; paired $\Delta$pp plotted in Figure~\ref{fig:cross_scale}(b)). Held-out KL and entropy shift $\Delta H$ are measured over 48 clean traces (Base $H_0 = 0.1817$\,nats). All six variants are evaluated together in a standalone full-token vLLM diagnostic run for exact loop logging; because BF16 continuous-batching differences can perturb individual greedy $T=0$ branches across separate runs on 100 hard math problems, absolute AIME/AMC-100 scores differ from Table~\ref{tab:8b_main}'s multi-benchmark harness while within-run comparisons remain strictly paired.}
  \label{tab:8b_ablation}
  \footnotesize
  \setlength{\tabcolsep}{4.5pt}
  \begin{tabular}{@{}llrrcc@{}}
    \toprule
    Variant & Training Signal & Held-out & $\Delta H$ & AIME/AMC-100 & BBH-Logic (250, OOD) \\
     & (Site Selection) & KL $\downarrow$ & (nats) & Acc (\%) $\uparrow$ / Loop (\%) $\downarrow$ & Acc (\%) $\uparrow$ / Loop (\%) $\downarrow$ \\
    \midrule
    Base & -- & 0 & 0.0000 & 51.0 / 16.0 & 76.8 / 9.2 \\
    Full-Escape SFT & 49 pivots + full cont. & 0.00227 & $-0.0077$ & 45.0 / 17.0 & 69.2$^*$ / 5.2 \\
    Target-Edit & 105 verified targets & 0.00112 & $+0.0007$ & \textbf{61.0$^*$} / \textbf{1.0} & 78.0 / \textbf{0.8} \\
    LoopEdit-Filter & 105 swap-rescuable & 0.00051 & $+0.0028$ & 57.0 / 4.0 & \textbf{85.2$^{**}$} / 3.6 \\
    \textbf{\LoopEdit{} (Ours)} & \textbf{105 zero-filter forks} & 0.00034 & $+0.0017$ & 54.0 / 2.0 & 82.0 / 2.4 \\
    \textbf{\LoopEdit{}-Hard} & \textbf{105 15-try-failed forks} & \textbf{0.00028} & $+0.0013$ & \textbf{61.0$^*$} / 5.0 & 82.8$^*$ / 4.0 \\
    \bottomrule
  \end{tabular}
\end{table}

\paragraph{Same-site edit-loss decomposition.}
To isolate each term of Equation~\eqref{eq:kl_decomp}, we train three controls on the exact same 105 fork sites, 200 clean anchors, and optimizer settings as \LoopEdit{}: Fixed-$v_2$ (pushing the unverified runner-up $v_2$), Weighted UL (initial-weight unlikelihood without finite cap or ratio anchor), and Binary KL (retaining $\tau_h$ without the non-copy ratio term; Table~\ref{tab:8b_loss_ablation}). Pushing an unverified $v_2$ removes only 30.8\% of diagnostic loops ($39 \to 27$), whereas all three open-exit anti-copy losses eliminate 80\%--90\% of loops. Restoring the non-copy ratio term (Binary KL $\to$ \LoopEdit{}) cuts held-out KL drift by \textbf{36.3\%} ($5.40 \times 10^{-4} \to 3.44 \times 10^{-4}$) and improves both five-benchmark macro averages and $T=1.0$ math accuracy. Dropping both the cap and ratio lock (Weighted UL) doubles KL drift ($0.00067$) to reach a more aggressive $T=0$ operating point (4 loops, 77.67\% macro), but pulls the three-math $T=1.0$ average below Base (69.72\% vs.\ 69.92\%). Full \LoopEdit{} achieves the lowest drift among effective loop-breaking losses and the highest $T=1.0$ math fidelity (70.89\%), while fitting directly into the cached-KL formulation of Proposition~\ref{prop:cached_kl}.

\begin{table}[tb]
  \centering
  \caption{\textbf{Edit-loss decomposition on identical 105 fork sites (\texttt{Qwen3-8B}, shared 200 clean anchors and optimizer settings).} The three open-exit losses share identical step-0 gradients and sequentially add the finite cap $\tau_h$ (Binary KL) and non-copy ratio anchor (\LoopEdit{}). 3-Math $T=1.0$ averages MATH-512, Olympiad-581, and AIME/AMC-100; Fixed-$v_2$ retains 27/350 loops and is not swept on the five-benchmark suite.}
  \label{tab:8b_loss_ablation}
  \footnotesize
  \setlength{\tabcolsep}{5pt}
  \begin{tabular}{@{}lrrrrr@{}}
    \toprule
    Loss Variant (Same 105 Sites) & Held-out & 350-Item & 5-Bench & 5-Bench & 3-Math \\
     & KL $\downarrow$ & Loops $\downarrow$ & $T=0$ $\uparrow$ & $T=1.0$ $\uparrow$ & $T=1.0$ $\uparrow$ \\
    \midrule
    Base & 0 & 39 & 72.78 & 74.56 & 69.92 \\
    Fixed-$v_2$ (push unverified $v_2$) & 0.00030 & 27 & -- & -- & -- \\
    Weighted UL (no cap, no ratio) & 0.00067 & \textbf{4} & \textbf{77.67} & 74.61 & 69.72 \\
    Binary KL (cap $\tau_h$, no ratio) & 0.00054 & 7 & 76.46 & 74.80 & 69.97 \\
    \textbf{\LoopEdit{} (cap $\bm{\tau}_h$ + ratio)} & 0.00034 & 8 & 76.80 & \textbf{75.04} & \textbf{70.89} \\
    \bottomrule
  \end{tabular}
\end{table}

\subsection{Targeting Linear-Attention Layers on 35B Hybrid MoE}
\label{sec:35b_gdn}

On \texttt{Qwen3.5-35B-A3B}, updating only the 30 GDN linear-attention projection layers (2.92\% of parameters) eliminates periodic loops at scale (Table~\ref{tab:35b_main}). Across all 712 main evaluation traces, standalone \LoopEdit{} cuts periodic loops from 54 to \textbf{5} ($\bm{-90.7\%}$), raises GPQA-Diamond $T=0$ accuracy from 65.7\% to \textbf{79.8\%} ($+14.1$\,pp, $p = 2\times 10^{-6}$), and lifts pooled accuracy from 78.5\% to \textbf{84.8\%} ($+6.3$\,pp).

A controlled scope ablation on identical 51 fork sites at matched held-out KL ($7.4\text{--}8.2 \times 10^{-4}$; Table~\ref{tab:35b_mod}) confirms the value of restricting updates to GDN: compared with also unfreezing all 10 full-attention layers and 40 shared experts (4.07\% of parameters), GDN-only editing leads by 0.8--1.5\,pp across GPQA-Diamond and MMLU-128 while cutting clean-item regressions nearly in half. Yet standalone \LoopEdit{} still leaves 42 non-loop overthinking truncations, motivating joint CoT compression next.

\section{Composing with Chain-of-Thought Compression and Output Geometry}
\label{sec:synergy}

\subsection{Compressing Overthinking Exposes Loops; Sequential Editing Cures Both}
\label{sec:dual_forces}

\begin{figure}[t]
  \centering
  \includegraphics[width=\linewidth]{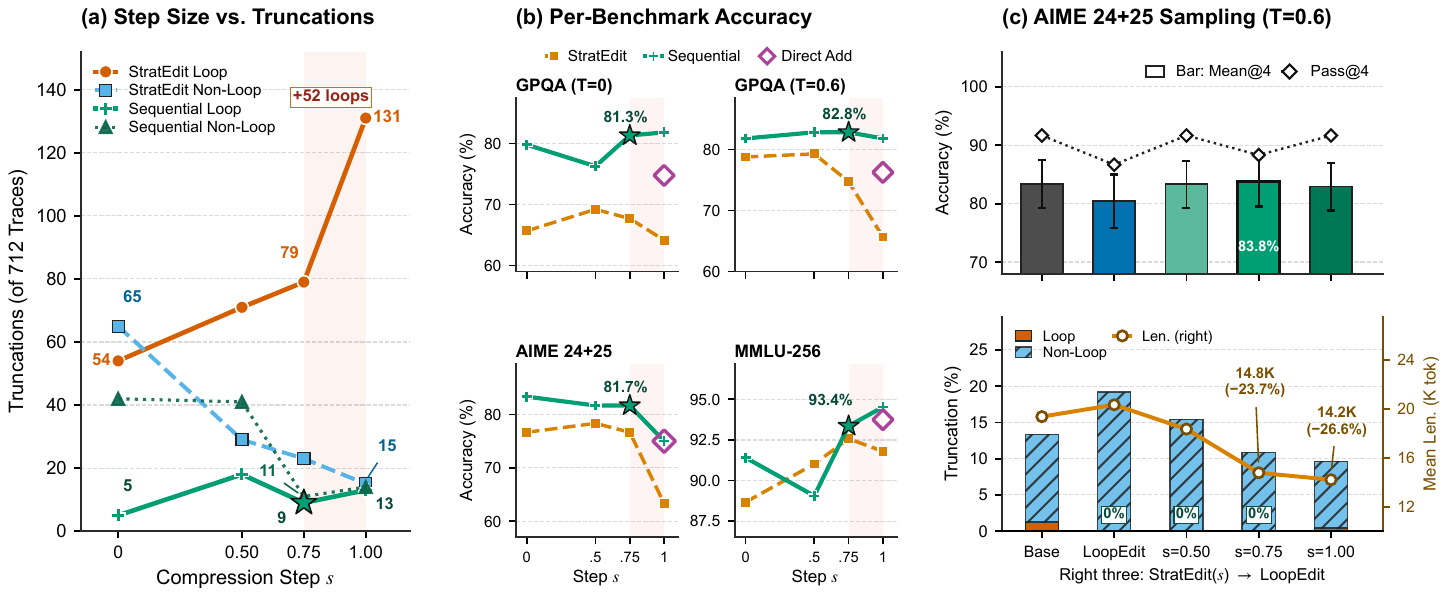}
  \caption{\textbf{Step-size trade-off, per-benchmark accuracy, and low-temperature AIME 24+25 sampling.}
  (a)~Periodic and non-loop truncation counts versus compression step $s \in [0, 1]$ ($s=0$ marks Base and standalone \LoopEdit{}): non-loop truncations fall monotonically while periodic loops surge past $s=0.75$; sequential editing suppresses both regimes.
  (b)~Per-benchmark accuracy across the four main 35B evaluations, where sequential editing avoids the 32K collapse of standalone compression.
  (c)~AIME 24+25 multi-sample decoding at $T=0.6$ (4 rollouts/item, 60-problem cluster SEs): at $s \ge 0.75$, sequential editing preserves zero or near-zero loops and steady accuracy while lowering truncation and cutting mean length by 23.7\%--26.6\%.}
  \label{fig:dual_forces}
\end{figure}

Standalone \LoopEdit{} and static CoT compression via \StratEdit{} \citep{lin2026stratedit} each cure only half of context exhaustion (Table~\ref{tab:35b_main}, Figure~\ref{fig:dual_forces}). Standalone \LoopEdit{} removes over 90\% of periodic loops yet leaves 42 non-loop truncations and a 10,749-token mean length. Standalone \StratEdit{} lowers non-loop truncations from 65 to 15, but trimming reflective buffers causes unresolved stalls to fall earlier into periodic GDN attractors. Plotting both truncation counts against step size $s$ (Figure~\ref{fig:dual_forces}(a)) exposes a clear mechanistic knee: past $s=0.75$, the periodic-loop slope steepens over $6\times$, pushing full-step $\text{\StratEdit}(1.00)$ to \textbf{131} loops and dropping pooled accuracy to 74.4\%. Even the strongest standalone compression step, $\text{\StratEdit}(0.50)$, retains 71 loops and trails standalone \LoopEdit{} by 4.2\,pp ($p = 8\times 10^{-4}$).

\begin{table}[t]
  \centering
  \caption{\textbf{\texttt{Qwen3.5-35B-A3B} main evaluation results (514 unique problems / 712 traces).} Settings: GPQA-Diamond (198 items, 32K) at $T=0$ and $T=0.6$, AIME 24+25 (60 items, 32K) at $T=0$, and MMLU-256 (256 items, 8K) at $T=0$. Standalone \StratEdit{} modifies under 0.25\% of weights; \LoopEdit{} unfreezes 2.92\% GDN projection parameters. Full 10-model breakdowns and 514-cluster bootstrap CIs appear in Tables~\ref{tab:35b_acc}--\ref{tab:bootstrap}.}
  \label{tab:35b_main}
  \scriptsize
  \setlength{\tabcolsep}{2.7pt}
  \begin{tabular}{@{}lrrrrrrrrr@{}}
    \toprule
    Model & GPQA & GPQA & AIME & MMLU & 4-Set & Pooled & Trunc & Loop / & Mean Len $\downarrow$ \\
     & $T=0$ & $T=0.6$ & $T=0$ & 256 & Macro $\uparrow$ & Acc $\uparrow$ & (\%) $\downarrow$ & NL $\downarrow$ & (vs.\ Base) \\
    \midrule
    Base & 65.66 & 78.79 & 76.67 & 88.67 & 77.45 & 78.51 & 16.71 & 54 / 65 & 12,345 (--) \\
    \LoopEdit{} Only & 79.80 & 81.82 & \textbf{83.33} & 91.41 & 84.09 & 84.83 & 6.60 & \textbf{5} / 42 & 10,749 ($-12.9\%$) \\
    \midrule
    $\text{\StratEdit}(0.50)$ & 69.19 & 79.29 & 78.33 & 91.02 & 79.46 & 80.62 & 14.04 & 71 / 29 & 10,032 ($-18.7\%$) \\
    $\text{\StratEdit}(0.75)$ & 67.68 & 74.75 & 76.67 & 92.58 & 77.92 & 79.35 & 14.33 & 79 / 23 & 9,298 ($-24.7\%$) \\
    $\text{\StratEdit}(1.00)$ & 64.14 & 65.66 & 63.33 & 91.80 & 71.23 & 74.44 & 20.51 & 131 / 15 & 9,848 ($-20.2\%$) \\
    \midrule
    $\text{\StratEdit}(1.00) + \text{\LoopEdit}$ & 74.75 & 76.26 & 75.00 & 93.75 & 79.94 & 82.02 & 7.02 & 43 / \textbf{7} & 7,454 ($-39.6\%$) \\
    $\text{\StratEdit}(0.50) \seqarrow \text{\LoopEdit}$ & 76.26 & \textbf{82.83} & 81.67 & 89.06 & 82.46 & 83.15 & 8.29 & 18 / 41 & 9,404 ($-23.8\%$) \\
    \bseqedit{0.75} & 81.31 & \textbf{82.83} & 81.67 & 93.36 & \textbf{84.79} & \textbf{86.10} & \textbf{2.81} & 9 / 11 & 7,225 ($-41.5\%$) \\
    \bseqedit{1.00} & \textbf{81.82} & 81.82 & 75.00 & \textbf{94.53} & 83.29 & 85.81 & 3.79 & 13 / 14 & \textbf{6,552 ($\bm{-46.9\%}$)} \\
    \bottomrule
  \end{tabular}
\end{table}

Intervening at this knee via \bseqedit{0.75} resolves both failure modes together. It eliminates 91.1\% of the periodic loops in its $\text{\StratEdit}(0.75)$ starting checkpoint (72 of 79; Table~\ref{tab:loop_fate}). Relative to Base, total truncation drops from 16.7\% to \textbf{2.8\%}, pooled accuracy climbs by \textbf{+7.6\,pp} to \textbf{86.1\%} ($p < 10^{-4}$), and mean output shortens by \textbf{41.5\%}; relative to standalone \LoopEdit{}, truncation drops by more than half and mean length falls by another 32.8\% (bootstrap CIs in Table~\ref{tab:bootstrap}). At $s=0.50$, compression is too mild to keep non-loop truncations from rebounding to 41; for maximum throughput, \bseqedit{1.00} retains \textbf{85.8\%} pooled accuracy at a \textbf{46.9\%} length reduction, with 0\% truncation and \textbf{94.5\%} accuracy on MMLU-256.

Decomposing all 712 traces by pre-edit Base outcome (Table~\ref{tab:base_decomp}) shows that the $+54$ net solved gain ($+7.58$\,pp) comes almost entirely from rescuing 70 previously truncated items ($+37$ periodic loops and $+33$ non-loop truncations), outweighing the $-16$ net shift across the 593 Base-complete items.

\begin{table}[t]
  \centering
  \caption{\textbf{Net accuracy decomposition by pre-edit Base outcome across 712 traces on \texttt{Qwen3.5-35B-A3B}.} Each entry reports net solved change (wrong$\to$right minus right$\to$wrong).}
  \label{tab:base_decomp}
  \small
  \begin{tabular}{@{}lrrr@{}}
    \toprule
    Pre-Edit Base Outcome & Traces & \LoopEdit{} Only & $\text{\StratEdit}(0.75) \seqarrow \text{\LoopEdit}$ \\
    \midrule
    Periodic loop truncation & 54 & $+34$ & $+37$ \\
    Non-loop overthinking truncation & 65 & $+23$ & $+33$ \\
    Normal completion & 593 & $-12$ (7W / 19L) & $-16$ (8W / 24L) \\
    \midrule
    \textbf{Total} & \textbf{712} & \textbf{+45 (+6.32\,pp)} & \textbf{+54 (+7.58\,pp)} \\
    \bottomrule
  \end{tabular}
\end{table}

\paragraph{Low-temperature multi-sample decoding and residual depth boundary.}
On AIME 2024+2025 at $T=0.6$ (Figure~\ref{fig:dual_forces}(c), Table~\ref{tab:aime_t06}), Base rarely loops (1.3\%). Standalone \LoopEdit{} eliminates those loops (0.0\%), yet without length control it lengthens long derivations by 5.0\% and nudges Mean@4 down to 80.4\%. Sequential composition removes this overhead: $\text{\StratEdit}(0.75) \seqarrow \text{\LoopEdit}$ maintains \textbf{0.0\% loops} and 83.8\% Mean@4 while shortening output by 23.7\%, and $\text{\StratEdit}(1.00) \seqarrow \text{\LoopEdit}$ holds Base's full 91.7\% Pass@4 while lowering truncation to 9.6\% and length by 26.6\%. Finally, inspecting the 9 residual loops of $\text{\StratEdit}(0.75) \seqarrow \text{\LoopEdit}$ reveals a clean context-depth boundary: \textbf{6 of 8 (75\%) on the 32K suites} begin after 8K generated tokens (9.3K--25.7K; representative early- and late-stage examples in Appendix~\ref{app:examples}), well beyond its 0.4K--5.8K total-token training fork prefixes. A proof-of-concept late-fork mix in Appendix~\ref{app:late_loops} lifts AIME $T=0$ from 75.0\% to \textbf{85.0\%} ($p = 0.031$), confirming that ultra-long loops obey the same single-token anti-copy mechanism.

\subsection{Why Orthogonal Weight Updates Still Interfere}
\label{sec:geometry}

\begin{figure}[t]
  \centering
  \includegraphics[width=\linewidth]{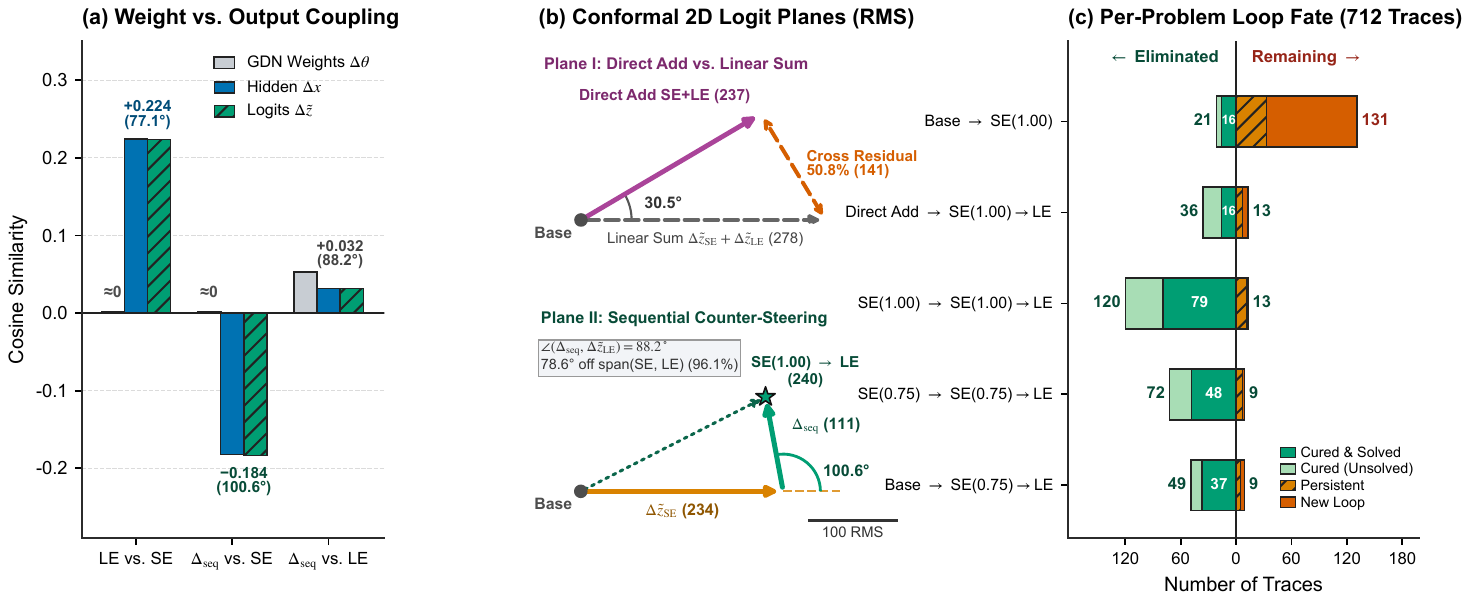}
  \caption{\textbf{Parameter orthogonality versus output-space geometry ($s=1.00$), measured across 117,174 common-prefix tokens from 48 held-out Base clean traces.} Here $\mathrm{SE} = \text{\StratEdit}(1.00)$, $\mathrm{LE} = \text{\LoopEdit}$ Only, and $\Delta_{\mathrm{seq}}$ is the second-stage sequential increment relative to $\mathrm{SE}$.
  (a)~Cosine similarities across GDN weights $\Delta\theta$, final hidden states $\Delta x$, and zero-mean logits $\Delta\tilde{z}$.
  (b)~Two equal-aspect 2D cross-sections of per-token logit shifts (vector lengths and labels denote per-token $\ell_2$-norm RMS, $\sqrt{\frac{1}{N}\sum_h \|\Delta\tilde{z}(h)\|_2^2}$ over $N=117{,}174$ prefixes, scaling with $\sqrt{|V|}\approx 498$): Plane~I shows direct addition deflecting by $30.5^\circ$ from linear superposition with a 50.8\% cross-residual; Plane~II shows sequential editing counter-steering against $\Delta\tilde{z}_{\mathrm{SE}}$ at $100.6^\circ$, sitting $88.2^\circ$ from $\Delta\tilde{z}_{\mathrm{LE}}$ and $78.6^\circ$ off $\mathrm{span}(\Delta\tilde{z}_{\mathrm{SE}}, \Delta\tilde{z}_{\mathrm{LE}})$ (96.1\% out-of-plane energy).
  (c)~Per-problem fate of periodic loops across 712 traces (left: eliminated, white digits mark cured and solved; right: remaining).}
  \label{fig:geometry}
\end{figure}

Offline weight addition $\text{\StratEdit}(1.00) + \text{\LoopEdit}$ trails sequential editing $\text{\StratEdit}(1.00) \seqarrow \text{\LoopEdit}$ by 3.8\,pp in pooled accuracy ($p = 0.0006$; Table~\ref{tab:bootstrap}) and leaves 43 periodic loops unresolved (Table~\ref{tab:35b_main}). Yet FP64 weight measurements show that the base loop update $\Delta\theta_{\mathrm{LE}}$ and full-step compression update $\Delta\theta_{\mathrm{SE}}$ are nearly perpendicular: $89.98^\circ$ ($\cos = +0.0003$) across all 34.66B parameters and $89.93^\circ$ ($\cos = +0.0012$) inside the shared 1.01B GDN subspace. Why do two orthogonal weight updates interfere so strongly when added?

We feed all 117K token prefixes $h$ from the 48 held-out Base clean traces into every model and compute the final hidden shift $\Delta x = x_\theta(h) - x_{\theta_0}(h)$ and mean-centered logit shift $\Delta\tilde{z}$, concatenating across positions to compute global $\ell_2$ cosines and residual ratios (full FP64 values in Table~\ref{tab:geometry}). Across a 40-layer nonlinear network, direct weight addition produces the linear sum of individual shifts plus a \textbf{nonlinear cross-residual} $\mathcal{R}_{\mathrm{cross}}$:
\begin{equation}
  \Delta\tilde{z}(\theta_0 + \Delta\theta_{\mathrm{SE}} + \Delta\theta_{\mathrm{LE}})
  = \Delta\tilde{z}_{\mathrm{SE}} + \Delta\tilde{z}_{\mathrm{LE}} + \mathcal{R}_{\mathrm{cross}}(\Delta\theta_{\mathrm{SE}}, \Delta\theta_{\mathrm{LE}}).
  \label{eq:cross_residual}
\end{equation}

Figure~\ref{fig:geometry} and Table~\ref{tab:geometry} establish three geometric facts:
\begin{itemize}
  \item \textbf{Orthogonal weights couple positively in output space.} Propagating two $89.93^\circ$-orthogonal updates through the anisotropic Jacobians, normalizations, and GDN recurrences of 40 layers narrows their angle to $77.1^\circ$ ($\cos = +0.224$) in both hidden and logit spaces (Figure~\ref{fig:geometry}(a)).
  \item \textbf{A 50.8\% cross-residual marks departure from the local tangent space.} Inside the base model's local linear neighborhood \citep{ortiz2023tangent}, linear superposition holds with zero cross-residual regardless of output angle. Instead, $\text{\StratEdit}(1.00) + \text{\LoopEdit}$ deflects $30.5^\circ$ from $\Delta\tilde{z}_{\mathrm{SE}} + \Delta\tilde{z}_{\mathrm{LE}}$ with a \textbf{50.8\%} cross-residual (Figure~\ref{fig:geometry}(b), Plane~I): compression pushes hidden activations out of the base linear regime and misaligns the offline loop patch.
  \item \textbf{Sequential editing counter-steers along a fresh out-of-plane direction.} The second-stage update $\Delta_{\mathrm{seq}}$ stays $89.90^\circ$-orthogonal to $\Delta\theta_{\mathrm{SE}}$ in weights and retains 99.2\% top-1 agreement with $\text{\StratEdit}(1.00)$. In logit space, it forms an obtuse $\bm{100.6^\circ}$ angle ($\cos = -0.184$) with $+\Delta\tilde{z}_{\mathrm{SE}}$, placing roughly 97\% of its energy orthogonal to compression while counter-steering against compression drift. At the same time, it sits nearly perpendicular ($\bm{88.2^\circ}$) to the old base loop shift $\Delta\tilde{z}_{\mathrm{LE}}$ and forms a $\bm{78.6^\circ}$ angle with the plane $\mathrm{span}(\Delta\tilde{z}_{\mathrm{SE}}, \Delta\tilde{z}_{\mathrm{LE}})$, placing \textbf{96.1\%} of its energy outside that span (Figure~\ref{fig:geometry}(b), Plane~II). As a result, $\text{\StratEdit}(0.75) \seqarrow \text{\LoopEdit}$ and $\text{\StratEdit}(1.00) \seqarrow \text{\LoopEdit}$ eliminate 91.1\% and 91.6\% of their starting checkpoints' loops and convert over 60\% into correct answers (Figure~\ref{fig:geometry}(c), Table~\ref{tab:loop_fate}).
\end{itemize}

\section{Related Work}
\label{sec:related}

\paragraph{Repetition degeneration and loop mitigation.}
Low-temperature repetition in autoregressive models \citep{holtzman2020degeneration} stems from copying feedback in induction heads \citep{olsson2022induction} and self-reinforcing hidden-state similarity \citep{xu2022breakloop}; in hybrid architectures combining state-space or gated delta-rule layers with full attention \citep{dao2024mamba2,qwen2026qwen35,yang2025gdn}, finite-capacity linear recurrent states readily lock into periodic fixed points when derivations stall \citep{weng2026lost}. Nucleus sampling \citep{holtzman2020degeneration} sacrifices deterministic decoding, and global repetition penalties suppress valid mathematical symbols. Training-time remedies such as unlikelihood training \citep{welleck2020unlikelihood} and sequence-level loop-breaking fine-tuning \citep{xu2022breakloop} apply negative losses across full sequences. On long-CoT reasoning models \citep{deepseek2025r1,shao2024deepseekmath}, we show that neither global penalties nor entropy-contracting long-continuation SFT \citep{chu2025sft,shenfeld2025razor} is necessary: order-preserving anti-copy editing on dozens of loop-onset fork tokens dissolves the weight-level attractor directly.

\paragraph{Overthinking and chain-of-thought compression.}
Redundant post-answer verification \citep{chen2024overthinking,sui2025stop,yeo2025demystifying} has been tackled through length-penalized RL \citep{aggarwal2025l1,arora2025training,luo2025o1pruner}, test-time budget forcing or reflection-token suppression \citep{muennighoff2025s1,wang2025nowait}, and zero-overhead merging or static weight editing \citep{wu2025merging}, such as \StratEdit{} \citep{lin2026stratedit} along empirical Fisher principal directions \citep{lin2026steepest}. We uncover the coupled trade-off between these failure modes: compressing overthinking removes reflective buffers and exposes latent periodic loops, which single-round sequential editing eliminates together.

\paragraph{Localized weight editing and model-merging geometry.}
Post-training behavioral shifts often concentrate in small subnetworks \citep{lin2026steepest,mukherjee2025subnetworks}. Localized editors such as ROME \citep{meng2022locating} and AlphaEdit \citep{fang2025alphaedit} alter targeted behaviors while limiting off-target drift; we extend this paradigm to full-vocabulary anchoring via an exact, reference-free frozen-head KL cache. For combining weight updates, task arithmetic \citep{ilharco2023task} and sparse merging \citep{matena2022merging,yadav2023ties,yu2024dare} rely on parameter orthogonality or sparsity to reduce conflict, while \citet{ortiz2023tangent} show on vision classifiers that linear additivity requires staying inside the local tangent space. Extending that analysis to a 35B autoregressive reasoning model, we quantify strong deep nonlinear cross-interference between orthogonal updates and explain how sequential editing resolves it.

\section{Conclusion}
\label{sec:conclusion}

Verbatim periodic loops in low-temperature and greedy reasoning are not signs of exhausted problem-solving capacity, but self-deepening weight attractors that local decoding-time token swaps fail to escape reliably. We introduced \textbf{\LoopEdit{}}, which edits 42--105 loop-onset fork tokens with a KL-minimal order-preserving anti-copy target while anchoring normal reasoning via an exact frozen-head offline KL cache, requiring no human pivot demonstrations, verified continuation rollouts, or online reference models. Dissolving the repetition attractor unlocks autonomous recovery on both \texttt{Qwen3-8B} and \texttt{Qwen3.5-35B-A3B}, modifying only the 2.92\% GDN linear-attention projections on the 35B model. Composing \LoopEdit{} with static CoT compression (\StratEdit{}) reveals that $89.98^\circ$-orthogonal weight deltas still generate a 50.8\% nonlinear logit cross-residual across 40 layers; applying single-round sequential editing $\text{\StratEdit}(0.75) \seqarrow \text{\LoopEdit}$ at the compression loop knee lowers 35B total truncation to 2.8\%, shortens output by 41.5\%, and lifts pooled accuracy to 86.1\%.

More broadly, these results show that seemingly global reasoning collapses can originate in compact, localized weight circuits amenable to surgical single-token repair without RL retraining or entropy-collapsing SFT. When multiple behavioral edits must be combined in deep networks, function-space sequential composition provides a principled way to overcome the breakdown of weight-space orthogonality. Extending this lightweight editing paradigm to ultra-long reasoning horizons and broader hybrid architectures \citep{dao2024mamba2,deepseek2025r1,kimi2025k15,yang2025gdn} opens a practical path toward controllable post-training refinement.

{\small
\bibliographystyle{plainnat}
\setlength{\bibsep}{0.9pt plus 0.3pt}
\bibliography{references}
}

\clearpage
\appendix
\numberwithin{table}{section}
\numberwithin{figure}{section}
\numberwithin{equation}{section}

\section*{Appendix Overview}
\begin{center}
\small
\begin{tabularx}{\linewidth}{@{}l X l@{}}
\toprule
\textbf{Appendix} & \textbf{Contents} & \textbf{Main Text} \\
\midrule
\textbf{Appendix~\ref{app:details}} & Formal loop criterion, proofs of Propositions~\ref{prop:anticopy}--\ref{prop:cached_kl}, datasets, hyperparameters, and 35B streaming training & \S\ref{sec:method}, \S\ref{sec:setup} \\ \addlinespace[2.5pt]
\textbf{Appendix~\ref{app:results}} & \texttt{Qwen3-0.6B} scaling, 35B module ablation, full 10-model breakdown, AIME $T=0.6$, bootstrap CIs, output geometry, and late-stage loops & \S\ref{sec:cross_scale}, \S\ref{sec:synergy} \\ \addlinespace[2.5pt]
\textbf{Appendix~\ref{app:examples}} & Verbatim GPQA-Diamond early-stage and late-stage ($>10\text{K}$) periodic loop transcripts & \S\ref{sec:intro}, \S\ref{sec:dual_forces}, App.~\ref{app:late_loops} \\
\bottomrule
\end{tabularx}
\end{center}

\section{Formal Definitions, Proofs, and Implementation Details}
\label{app:details}

\subsection{Formal Criterion for Periodic Repetition Loops}
\label{app:loop_def}

Let a language model $\pi_\theta$ generate a 0-indexed token sequence $y_{0:L-1}$ under context budget $\Lmax$. If the sequence exhausts the budget ($L = \Lmax$) without normal termination (closing \closethink{} and emitting a stop token in thinking mode, or emitting a stop token directly in non-thinking mode), and there exists a minimum positive period $P \in [2, P_{\max}]$ such that the final three blocks of length $P$ match token-for-token,
\begin{equation}
  y_{L - 3P : L - 2P - 1} = y_{L - 2P : L - P - 1} = y_{L - P : L - 1},
\end{equation}
we define the start of the maximal periodic suffix for period $P$ as
\begin{equation}
  t_{\mathrm{start}} = \min\!\big\{t \in [0, L - 3P] : \forall j \in [t, L - P - 1],\; y_j = y_{j+P}\big\},
\end{equation}
which handles mid-cycle truncation at $\Lmax$ directly. If the repeated suffix spans at least $L - t_{\mathrm{start}} \ge 128$ tokens, the sequence is classified as a \textbf{periodic repetition loop}; all other budget-exhausted incomplete sequences are classified as \textbf{non-loop overthinking truncations}. The interval $[t_{\mathrm{start}},\, t_{\mathrm{start}} + P - 1]$ is the \emph{first pass}, and each subsequent interval $[t_{\mathrm{start}} + kP,\, t_{\mathrm{start}} + (k+1)P - 1]$ ($k \ge 1$) is \emph{Copy~\#$k$}. In our implementation, we search periods up to $P_{\max} \in \{199, 299, 399\}$ on 0.6B, 8B, and 35B respectively (requiring minimum length $L \ge 256$).

\subsection{Proof of Proposition~\ref{prop:anticopy}}
\label{app:proof_prop1}

\begin{proof}
Let $p_c = \pi_0(c \mid h) \in (0, 1)$ and $p_{v_2} = \max_{v \neq c} \pi_0(v \mid h) \in (0, 1 - p_c]$. Because $\tau \in (0, 0.5)$ and $m > 0$, Equation~\eqref{eq:tau_h} ensures $\tau_h \in (0, \min(0.5,\, p_c))$, so the feasible set $\mathcal{Q}_h = \{q \in \Delta^{|V|-1} : q(c) \le \tau_h\}$ is nonempty, convex, and compact. For any $q \in \mathcal{Q}_h$, let $\alpha = q(c) \in [0, \tau_h]$ and define the conditional distributions over $V \setminus \{c\}$ by $\tilde{q}(v) = q(v)/(1 - \alpha)$ and $\tilde{\pi}_0(v) = \pi_0(v \mid h)/(1 - p_c)$. By the chain rule for KL divergence,
\begin{equation*}
  \KL\!\big(q \,\|\, \pi_0(\cdot \mid h)\big)
  = \alpha \log \frac{\alpha}{p_c} + (1 - \alpha)\log \frac{1 - \alpha}{1 - p_c}
  + (1 - \alpha)\,\KL\!\big(\tilde{q} \,\|\, \tilde{\pi}_0\big).
\end{equation*}
For any fixed $\alpha \in [0, \tau_h]$, Gibbs' inequality implies that the third term achieves its unique minimum $0$ if and only if $\tilde{q} = \tilde{\pi}_0$, i.e., $q(v) = \pi_0(v \mid h)(1-\alpha)/(1-p_c)$ for all $v \neq c$. Differentiating the remaining binary KL with respect to $\alpha$ gives $\log\!\big(\alpha(1-p_c)/[(1-\alpha)p_c]\big)$, which is strictly negative on $(0, \tau_h]$ since $\alpha \le \tau_h \le 0.5\,p_c < p_c$. Hence the objective attains its unique global minimum at the boundary $\alpha = \tau_h$, yielding Equation~\eqref{eq:qh}.

Property~(i) follows directly from $\tau_h \le 0.5\,p_c$. For property~(ii), rearranging $\tau_h \le p_{v_2}/[e^m(1-p_c) + p_{v_2}]$ gives $q_h(v_2) = p_{v_2}(1-\tau_h)/(1-p_c) \ge e^m \tau_h = e^m q_h(c)$, and taking logarithms yields $\log(q_h(v_2)/q_h(c)) \ge m$. Property~(iii) holds because the uniform scaling factor $(1-\tau_h)/(1-p_c)$ cancels in the ratio $q_h(v_a)/q_h(v_b)$ for any $v_a, v_b \neq c$.
\end{proof}

\subsection{Proof of Proposition~\ref{prop:cached_kl}}
\label{app:proof_prop2}

\begin{proof}
With $W \in \R^{|V|\times d}$ frozen and $z_\theta(h) = W x_\theta$, substituting $\log \pi_\theta(v \mid h) = W_v^\top x_\theta - \log \sum_{u \in V} \exp(W_u^\top x_\theta)$ and using $\sum_{v \in V} q(v) = 1$ yields
\begin{align*}
  \KL\!\big(q \,\|\, \pi_\theta(\cdot \mid h)\big)
  &= \sum_{v \in V} q(v)\log q(v) - \sum_{v \in V} q(v)\big(W_v^\top x_\theta\big) + \log \sum_{u \in V} \exp\!\big(W_u^\top x_\theta\big) \\
  &= \log \sum_{u \in V} \exp\!\big(W_u^\top x_\theta\big) - \big\langle x_\theta,\, W^\top q \big\rangle - H(q).
\end{align*}
Setting $g_q = W^\top q \in \R^d$ gives the first identity in Equation~\eqref{eq:cached_kl}. Differentiating with respect to $x_\theta$, the log-partition term produces $\sum_{u \in V}\pi_\theta(u \mid h) W_u = W^\top \pi_\theta(\cdot \mid h)$, the inner product produces $-g_q$, and $H(q)$ is constant, yielding the second identity in Equation~\eqref{eq:cached_kl}. Because the log-partition term reuses the trainable model's own forward head, no reference model is needed in memory during training. At initialization $\theta = \theta_0$ on clean anchors $q = \pi_0(\cdot \mid h)$, we have $\pi_{\theta_0} = \pi_0$, so the gradient vanishes identically.
\end{proof}

\subsection{Checkpoints, Datasets, Evaluation Settings, and Hyperparameters}
\label{app:hparams}

\begin{itemize}
  \item \textbf{Checkpoints and zero-overlap pools.} Our self-trained GRPO base models are 12-round checkpoints of \texttt{Qwen3-0.6B} (two seeds) and a 24-round checkpoint of \texttt{Qwen3-8B}. All loop-harvesting and clean-anchor pools are deduplicated via exact normalized-text matching with zero overlap against every downstream benchmark. Loop-harvesting pool sizes are 1,822 prompts for \texttt{Qwen3-0.6B}, 2,419 for \texttt{Qwen3-8B}, 500 hard math prompts for \texttt{Qwen3.5-35B-A3B} Base (yielding 28 loops under 16K, of which the 17 starting within 8K fit single-step backward memory), and 300--520 prompts for 35B sequential edits. Clean anchors use 201 training / 48 held-out traces for 0.6B, 200 / 48 for 8B (29,118 held-out tokens), and 160 / 48 for 35B (117,174 Base held-out tokens); (+Late) configures its 160 training traces as 112 standard short traces and 48 long 16K traces.
  \item \textbf{Fork sampling and swap-probe protocol.} On 0.6B, early fork extraction yields 52--59 sites across 37--41 rescuable loops (Table~\ref{tab:hparams}). On 8B, each loop contributes its lowest-margin site in Copy~\#1 (105 sites / 105 loops). On 35B Base and standard sequential runs, each loop contributes the 2 lowest-margin sites in Copy~\#1 and 1 in Copy~\#2 (42--84 sites); (+Late) mixes 60 standard forks with 60 late-stage forks starting between 7.5K and 11.7K tokens (120 sites). Table~\ref{tab:swap} counts valid single-step swap sites satisfying $v_2 \neq c$ with at least 256 remaining tokens (14 of 17 sites on 35B, 11 of which re-enter periodic loops). The 15-try search rolls out to 4K on 8B and 8K on 35B with 512-token early loop pruning (3,078 rollouts across 208 8B loops; Target-Edit and LoopEdit-Filter extract 105 sites from answer-correct continuations across the 56 rescued loops).
  \item \textbf{Numerics, batching, and decoding.} We compute $r_h$ via masked softmax over $V \setminus \{c\}$ to avoid cancellation as $p_c \to 1$. Both 8B and 35B runs use an 8-NPU global batch of 8 forks and 8 clean traces ($\approx 14\text{K--}18\text{K}$ tokens/step) with AdamW, cosine decay, and $\tau = 0.05$ (Table~\ref{tab:hparams}). Table~\ref{tab:hparams} measures held-out KL on each starting checkpoint's 48 held-out traces, whereas Table~\ref{tab:35b_acc} and \S\ref{sec:geometry} use the 48-trace Base common prefix (offline cached KL matches full-vocabulary KL within $2 \times 10^{-6}$). All vLLM evaluations disable repetition penalties (\texttt{presence\_penalty=0.0}, \texttt{repetition\_penalty=1.0}), with \texttt{top\_p=1.0} at $T=0$ and \texttt{top\_p=0.95} at $T \in \{0.6, 1.0\}$ (\texttt{top\_k=20} on 35B).
\end{itemize}

\begin{table}[htbp]
  \centering
  \caption{\textbf{Training hyperparameters and held-out distribution drift relative to each starting checkpoint.} Shorthand: $\mathrm{SE} = \text{\StratEdit}$, $\mathrm{LE} = \text{\LoopEdit}$. All \LoopEdit{} runs fix $\tau = 0.05$; on 8B, LoopEdit-Filter, Target-Edit, and the Table~\ref{tab:8b_loss_ablation} loss controls share the same $(\beta, \text{steps}, \text{lr})$ as \LoopEdit{}. Embeddings and output head are frozen on dense runs (tied on 0.6B); Seed-1 drift is shown for 0.6B \LoopEdit{}. On 24 additional held-out long traces (140,122 tokens), (+Late) records KL $0.00211$ and $98.95\%$ top-1 agreement.}
  \label{tab:hparams}
  \scriptsize
  \setlength{\tabcolsep}{2.3pt}
  \begin{tabular}{@{}llrr@{\hspace{5.5pt}}lr@{}}
    \toprule
    Model \& Variant & Trainable Scope & Sites (Loops) & Clean & $(\beta,\, m,\, \text{steps},\, \text{lr})$ & Held-out KL / Top-1 \\
    \midrule
    0.6B LE (S1 / S2, filtered) & Backbone (73.9\%) & 52 (37) / 59 (41) & 201 & $(15, 1, 60, 5\text{e-}6 / 4\text{e-}6)$ & 0.00516 / 98.87\% \\
    0.6B Target-Edit (S1) & Backbone (73.9\%) & 52 (37) & 201 & $(15, \text{--}, 60, 5\text{e-}6)$ & 0.00590 / 98.61\% \\
    \midrule
    8B Full-Escape SFT & Backbone (84.8\%) & 49 cont.\ (49) & 200 & $(2, \text{--}, 60, 3\text{e-}6)$ & 0.00227 / 99.19\% \\
    8B LE & Backbone (84.8\%) & 105 (105) & 200 & $(15, 1, 60, 2\text{e-}6)$ & 0.00034 / 99.65\% \\
    8B LE-Hard & Backbone (84.8\%) & 105 (105) & 200 & $(15, 1, 60, 2\text{e-}6)$ & 0.00028 / 99.67\% \\
    \midrule
    35B LE Only & 30 GDN (2.92\%) & 51 (17) & 160 & $(15, 1, 32, 4\text{e-}6)$ & 0.00082 / 99.31\% \\
    35B LE-4.1\% & GDN+Attn+Sh.\ (4.07\%) & 51 (17) & 160 & $(15, 1, 32, 2\text{e-}6)$ & 0.00074 / 99.38\% \\
    35B $\mathrm{SE}(0.50)\seqarrow\mathrm{LE}$ & 30 GDN (2.92\%) & 42 (14) & 160 & $(12, 2, 36, 5\text{e-}6)$ & 0.00105 / 99.30\% \\
    35B $\mathrm{SE}(0.75)\seqarrow\mathrm{LE}$ & 30 GDN (2.92\%) & 84 (28) & 160 & $(12, 2, 36, 5\text{e-}6)$ & 0.00166 / 99.20\% \\
    35B $\mathrm{SE}(1.00)\seqarrow\mathrm{LE}$ & 30 GDN (2.92\%) & 84 (28) & 160 & $(12, 1, 36, 5\text{e-}6)$ & 0.00151 / 99.19\% \\
    35B $\mathrm{SE}(1.00)\seqarrow\mathrm{LE}$ (+Late) & 30 GDN (2.92\%) & 120 (20+20) & 160 (112+48) & $(12, 2, 36, 5\text{e-}6)$ & 0.00140 / 99.21\% \\
    \bottomrule
  \end{tabular}
\end{table}

\subsection{Single-Node 8-NPU Streaming Training for 35B MoE}
\label{app:system}

When editing \texttt{Qwen3.5-35B-A3B} on a single 8-NPU Ascend 910B3 node, 97.08\% of parameters stay frozen: the first 18--24 layers remain resident in HBM, while deeper frozen expert layers stream layer-by-layer from host RAM during forward and backward passes and free immediately after use. Gradients for the 2.92\% trainable GDN projections accumulate in a contiguous FP32 buffer updated by ZeRO-1 AdamW, reducing step time from 182.1\,s (full-layer offloading) to 27--41\,s at 36.4--52.9\,GiB peak HBM per NPU. A complete run (cache loading, 32--36 steps, and rewriting only the 2 of 14 \texttt{safetensors} shards containing GDN projections) finishes in 21--30 minutes, with HF32 and non-standard internal floating-point formats disabled.

\FloatBarrier
\section{Additional Experiments and Full Statistical Tables}
\label{app:results}

\subsection{\texttt{Qwen3-0.6B} Scaling, Order-Preservation Ablation, and 35B Module Scope}
\label{app:06b_and_mod}

Table~\ref{tab:06b} summarizes the \texttt{Qwen3-0.6B} experiments. Across both seeds on MATH-1024, single-token editing reduces periodic loops from 10.6\%--14.6\% to 1.8\%--3.1\% and raises accuracy (Target-Edit reaches $p \le 1.1\times 10^{-3}$ on both seeds; Seed-2 \LoopEdit{} reaches 62.60\% with 3.12\% loops). On zero-shot OOD BBH-Logic, however, 0.6B models still trail Full-Escape SFT by roughly 10\,pp (46.8\%--50.4\% vs.\ 56.4\%--61.6\%), contrasting with \texttt{Qwen3-8B} where Full-Escape SFT drops OOD accuracy by 7.6\,pp. Under a matched 52-site budget on Seed~1, blindly pushing the unverified runner-up $v_2$ drops MATH-512 to 59.38\% and collapses BBH-Logic to 35.6\% with 30.4\% loops (see \S\ref{sec:8b_results}, Table~\ref{tab:8b_loss_ablation} for the full same-site loss decomposition on 8B). Table~\ref{tab:35b_mod} details the 35B trainable-module scope ablation.

\begin{table}[htbp]
  \centering
  \caption{\textbf{\texttt{Qwen3-0.6B} dual-seed scaling comparison and target-construction ablation ($T=0$; the same base models show 0.0\% loops on MATH-1024 at $T=1.0$).} Base BBH-Logic accuracy is taken from full BBH-1000 runs (overall loop rates: 17.2\% / 14.8\%). The lower block compares target constructions at a 52-site budget on Seed~1.}
  \label{tab:06b}
  \small
  \setlength{\tabcolsep}{4pt}
  \resizebox{\linewidth}{!}{%
  \begin{tabular}{@{}llrc@{\;\;|\;\;}c@{\hspace{12pt}}c@{\;\;|\;\;}c@{}}
    \toprule
    Scope \& Model Variant & Supervision \& Sites & Held-out & \multicolumn{2}{c@{\hspace{12pt}}}{Math Acc $\uparrow$ / Loop $\downarrow$ (\%)} & \multicolumn{2}{c}{BBH-Logic (250, OOD) (\%)} \\
    \cmidrule(lr{12pt}){4-5}\cmidrule(l){6-7}
     & & KL & Seed 1 & Seed 2 & Seed 1 & Seed 2 \\
    \midrule
    \multicolumn{7}{@{}l}{\textit{Full Dual-Seed Comparison (MATH-1024)}} \\
    Base (Seed 1 / 2) & -- & 0 & 59.47 / 14.65 & 59.47 / 10.64 & 36.8 / -- & 35.2 / -- \\
    Full-Escape SFT (Seed 1 / 2) & Manual pivot + full cont. & -- & \textbf{65.53 / 0.29} & 64.16 / \textbf{0.78} & \textbf{61.6 / 0.4} & \textbf{56.4 / 0.8} \\
    Target-Edit (Seed 1 / 2) & 58 / 59 verified targets & -- & 65.43 / 2.05 & \textbf{64.26} / 1.76 & 51.2 / 4.8 & 46.0 / 7.2 \\
    \LoopEdit{} (Seed 2) & 59 order-preserving & -- & -- & 62.60 / 3.12 & -- & 46.8 / 10.0 \\
    \midrule
    \multicolumn{7}{@{}l}{\textit{Controlled Order-Preservation Ablation on Seed 1 (MATH-512)}} \\
    Base (Seed 1) & -- & 0 & \multicolumn{2}{c}{61.72 / 12.89} & \multicolumn{2}{c}{36.8 / --} \\
    \textbf{\LoopEdit{} (Seed 1)} & \textbf{52 order-preserving} & 0.00516 & \multicolumn{2}{c}{63.48 / \textbf{1.37}} & \multicolumn{2}{c}{\textbf{50.4 / 6.8}} \\
    Target-Edit (Seed 1) & 52 verified targets & 0.00590 & \multicolumn{2}{c}{\textbf{63.87 / 1.37}} & \multicolumn{2}{c}{\textbf{50.4} / 8.4} \\
    Unverified $v_2$-Push (Seed 1) & 52 push-$v_2$ (no ratio lock) & \textbf{0.00126} & \multicolumn{2}{c}{59.38 / 9.96} & \multicolumn{2}{c}{35.6 / 30.4} \\
    \bottomrule
  \end{tabular}}
\end{table}

\begin{table}[htbp]
  \centering
  \caption{\textbf{\texttt{Qwen3.5-35B-A3B} trainable-module scope ablation (identical 51 fork sites, $T=0$).}}
  \label{tab:35b_mod}
  \small
  \resizebox{\linewidth}{!}{%
  \begin{tabular}{@{}llrcc@{}}
    \toprule
    35B Configuration & Trainable Modules (Share) & Held-out & GPQA-Diamond (198, 16K) & MMLU-128 (128, 8K) \\
     & & KL & Acc $\uparrow$ / Loop $\downarrow$ (Regress.) & Acc $\uparrow$ / Loop $\downarrow$ (Regress.) \\
    \midrule
    Base & -- (0\%) & 0 & 62.12\% / 12.63\% (--) & 87.50\% / 1.56\% (--) \\
    \LoopEdit{}-4.1\% & GDN + Full Attn + Shared (4.07\%) & \textbf{0.00074} & 64.65\% / 1.01\% (16 items) & 91.41\% / \textbf{0.00\%} (1 item) \\
    \textbf{\LoopEdit{} (GDN Only)} & \textbf{30 GDN projections (2.92\%)} & 0.00082 & \textbf{66.16\% / 0.51\% (9 items)} & \textbf{92.19\% / 0.00\% (0 items)} \\
    \bottomrule
  \end{tabular}}
\end{table}

\FloatBarrier
\subsection{Full 10-Model Breakdown, AIME \texorpdfstring{$T=0.6$}{T=0.6}, Bootstrap CIs, and Geometry Table}
\label{app:35b_full}

Tables~\ref{tab:35b_acc}--\ref{tab:geometry} report complete per-benchmark accuracy, truncation and periodic loop rates, mean output lengths, AIME $T=0.6$ multi-sample decoding, per-problem loop transitions, 514-cluster paired bootstrap CIs, and exact FP64 parameter- and output-space geometry metrics on \texttt{Qwen3.5-35B-A3B}.

\begin{table}[htbp]
  \centering
  \caption{\textbf{Strict accuracy (\%) across all 10 \texttt{Qwen3.5-35B-A3B} configurations.} KL vs.\ Base is measured over the 48-trace Base common prefix (117,174 tokens); held-out KL for (+Late) relative to its starting checkpoint $\text{\StratEdit}(1.00)$ appears in Table~\ref{tab:hparams}.}
  \label{tab:35b_acc}
  \footnotesize
  \setlength{\tabcolsep}{3.6pt}
  \begin{tabular}{@{}lrrrrrrr@{}}
    \toprule
    Model Configuration & KL vs. & GPQA & GPQA & AIME & MMLU & 4-Set & Pooled Acc $\uparrow$ \\
     & Base & $T=0$ & $T=0.6$ & $T=0$ & 256 & Macro $\uparrow$ & (Solved / 712) \\
    \midrule
    Base & 0 & 65.66 & 78.79 & 76.67 & 88.67 & 77.45 & 78.51 (559) \\
    $\text{\StratEdit}(0.50)$ & 0.015 & 69.19 & 79.29 & 78.33 & 91.02 & 79.46 & 80.62 (574) \\
    $\text{\StratEdit}(0.75)$ & 0.031 & 67.68 & 74.75 & 76.67 & 92.58 & 77.92 & 79.35 (565) \\
    $\text{\StratEdit}(1.00)$ & 0.052 & 64.14 & 65.66 & 63.33 & 91.80 & 71.23 & 74.44 (530) \\
    \LoopEdit{} Only & 0.001 & 79.80 & 81.82 & 83.33 & 91.41 & 84.09 & 84.83 (604) \\
    $\text{\StratEdit}(1.00) + \text{\LoopEdit}$ & 0.053 & 74.75 & 76.26 & 75.00 & 93.75 & 79.94 & 82.02 (584) \\
    $\text{\StratEdit}(0.50) \seqarrow \text{\LoopEdit}$ & 0.015 & 76.26 & \textbf{82.83} & 81.67 & 89.06 & 82.46 & 83.15 (592) \\
    \bseqedit{0.75} & 0.034 & 81.31 & \textbf{82.83} & 81.67 & 93.36 & \textbf{84.79} & \textbf{86.10 (613)} \\
    \bseqedit{1.00} & 0.055 & \textbf{81.82} & 81.82 & 75.00 & \textbf{94.53} & 83.29 & 85.81 (611) \\
    $\text{\StratEdit}(1.00) \seqarrow \text{\LoopEdit}\text{ (+Late)}$ & -- & 77.78 & 81.31 & \textbf{85.00} & 93.36 & 84.36 & 84.97 (605) \\
    \bottomrule
  \end{tabular}
\end{table}

\begin{table}[htbp]
  \centering
  \caption{\textbf{Per-benchmark total truncation and periodic loop rates (\%) across all 10 \texttt{Qwen3.5-35B-A3B} models.}}
  \label{tab:35b_trunc}
  \small
  \setlength{\tabcolsep}{4pt}
  \resizebox{\linewidth}{!}{%
  \begin{tabular}{@{}lcccccc@{}}
    \toprule
    Model Configuration & GPQA $T=0$ & GPQA $T=0.6$ & AIME $T=0$ & MMLU-256 & Pooled & Pooled Loop / \\
     & Trunc / Loop & Trunc / Loop & Trunc / Loop & Trunc / Loop & Trunc (\%) $\downarrow$ & Non-Loop (count) $\downarrow$ \\
    \midrule
    Base & 28.8 / 15.2 & 12.6 / 7.1 & 21.7 / 6.7 & 9.4 / 2.3 & 16.71 & 54 / 65 \\
    $\text{\StratEdit}(0.50)$ & 24.2 / 18.7 & 13.1 / 9.6 & 20.0 / 11.7 & 5.5 / 3.1 & 14.04 & 71 / 29 \\
    $\text{\StratEdit}(0.75)$ & 24.2 / 20.7 & 16.7 / 13.1 & 21.7 / 13.3 & 3.1 / 1.6 & 14.33 & 79 / 23 \\
    $\text{\StratEdit}(1.00)$ & 30.8 / 29.3 & 27.3 / 25.3 & 36.7 / 26.7 & 3.5 / 2.7 & 20.51 & 131 / 15 \\
    \LoopEdit{} Only & 8.1 / \textbf{0.5} & 7.6 / 1.0 & 8.3 / \textbf{0.0} & 4.3 / 0.8 & 6.60 & \textbf{5} / 42 \\
    $\text{\StratEdit}(1.00) + \text{\LoopEdit}$ & 9.6 / 8.1 & 7.6 / 7.6 & 21.7 / 16.7 & 1.2 / 0.8 & 7.02 & 43 / \textbf{7} \\
    $\text{\StratEdit}(0.50) \seqarrow \text{\LoopEdit}$ & 10.1 / 6.6 & 5.6 / \textbf{0.5} & 13.3 / \textbf{0.0} & 7.8 / 1.6 & 8.29 & 18 / 41 \\
    \bseqedit{0.75} & \textbf{3.5} / 2.5 & \textbf{2.5} / 1.0 & \textbf{6.7} / 1.7 & 1.6 / 0.4 & \textbf{2.81} & 9 / 11 \\
    \bseqedit{1.00} & 4.5 / 3.0 & 4.0 / 1.0 & 16.7 / 8.3 & \textbf{0.0 / 0.0} & 3.79 & 13 / 14 \\
    $\text{\StratEdit}(1.00) \seqarrow \text{\LoopEdit}\text{ (+Late)}$ & 7.6 / 5.1 & 3.5 / \textbf{0.5} & 10.0 / 6.7 & 1.2 / \textbf{0.0} & 4.35 & 15 / 16 \\
    \bottomrule
  \end{tabular}}
\end{table}

\begin{table}[htbp]
  \centering
  \caption{\textbf{Per-benchmark mean output length (tokens) across all 10 \texttt{Qwen3.5-35B-A3B} models.}}
  \label{tab:35b_len}
  \small
  \resizebox{\linewidth}{!}{%
  \begin{tabular}{@{}lrrrrr@{}}
    \toprule
    Model Configuration & GPQA $T=0$ & GPQA $T=0.6$ & AIME $T=0$ & MMLU-256 & Pooled Mean Len $\downarrow$ \\
     & (32K) & (32K) & (32K) & (8K) & (vs.\ Base) \\
    \midrule
    Base & 16,954 & 17,429 & 18,632 & 3,375 & 12,345 (--) \\
    $\text{\StratEdit}(0.50)$ & 14,016 & 14,261 & 15,760 & 2,337 & 10,032 ($-18.7\%$) \\
    $\text{\StratEdit}(0.75)$ & 13,210 & 13,187 & 15,392 & 1,835 & 9,298 ($-24.7\%$) \\
    $\text{\StratEdit}(1.00)$ & 13,919 & 13,898 & 17,978 & 1,661 & 9,848 ($-20.2\%$) \\
    \LoopEdit{} Only & 13,318 & 16,264 & 17,556 & 2,901 & 10,749 ($-12.9\%$) \\
    $\text{\StratEdit}(1.00) + \text{\LoopEdit}$ & 9,601 & 10,400 & 16,024 & 1,506 & 7,454 ($-39.6\%$) \\
    $\text{\StratEdit}(0.50) \seqarrow \text{\LoopEdit}$ & 12,667 & 13,112 & 16,356 & 2,383 & 9,404 ($-23.8\%$) \\
    \bseqedit{0.75} & 9,287 & 10,152 & \textbf{14,157} & 1,742 & 7,225 ($-41.5\%$) \\
    \bseqedit{1.00} & \textbf{8,095} & \textbf{9,432} & 14,260 & \textbf{1,325} & \textbf{6,552 ($\bm{-46.9\%}$)} \\
    $\text{\StratEdit}(1.00) \seqarrow \text{\LoopEdit}\text{ (+Late)}$ & 9,650 & 9,854 & 14,329 & 1,530 & 7,181 ($-41.8\%$) \\
    \bottomrule
  \end{tabular}}
\end{table}

\begin{table}[htbp]
  \centering
  \caption{\textbf{\texttt{Qwen3.5-35B-A3B} multi-sample decoding on AIME 2024+2025 ($T=0.6$, 4 samples/item, 32K cap; corresponds to Figure~\ref{fig:dual_forces}(c)).}}
  \label{tab:aime_t06}
  \footnotesize
  \setlength{\tabcolsep}{4.5pt}
  \begin{tabular}{@{}lrrrrr@{}}
    \toprule
    Model & Mean@4 $\uparrow$ & Pass@4 $\uparrow$ & Trunc $\downarrow$ & Loop $\downarrow$ & Mean Len $\downarrow$ \\
     & (\%) & (\%) & (\%) & (\%) & (vs.\ Base) \\
    \midrule
    Base & 83.33 & \textbf{91.67} & 13.33 & 1.25 & 19,372 (--) \\
    \LoopEdit{} Only & 80.42 & 86.67 & 19.17 & \textbf{0.00} & 20,339 ($+5.0\%$) \\
    $\text{\StratEdit}(0.50) \seqarrow \text{\LoopEdit}$ & 83.33 & \textbf{91.67} & 15.42 & \textbf{0.00} & 18,354 ($-5.3\%$) \\
    \bseqedit{0.75} & \textbf{83.75} & 88.33 & 10.83 & \textbf{0.00} & 14,778 ($-23.7\%$) \\
    \bseqedit{1.00} & 82.92 & \textbf{91.67} & \textbf{9.58} & 0.42 & \textbf{14,210 ($\bm{-26.6\%}$)} \\
    \bottomrule
  \end{tabular}
\end{table}

\begin{table}[htbp]
  \centering
  \caption{\textbf{Per-problem periodic loop elimination and rescue statistics across 712 traces.} Shorthand: $\mathrm{SE} = \text{\StratEdit}$, $\mathrm{LE} = \text{\LoopEdit}$.}
  \label{tab:loop_fate}
  \footnotesize
  \setlength{\tabcolsep}{4pt}
  \begin{tabular}{@{}lrrrrr@{}}
    \toprule
    Starting Model $\to$ Target Model & Start & Eliminated (\%) $\uparrow$ & Persist.\ $\downarrow$ & New $\downarrow$ & Cured \& Solved (\%) $\uparrow$ \\
    \midrule
    Base $\to$ LE Only & 54 & 52 (\textbf{96.3\%}) & \textbf{2} & 3 & 34 (63.0\%) \\
    Base $\to$ $\mathrm{SE}(0.50 / 0.75 / 1.00)$ & 54 & 29 / 29 / 21 & 25 / 25 / 33 & 46 / 54 / 98 & 19 / 19 / 16 \\
    Base $\to$ \bseqshort{0.75} & 54 & 49 (90.7\%) & 5 & 4 & \textbf{37 (68.5\%)} \\
    $\mathrm{SE}(0.75) \to$ \bseqshort{0.75} & 79 & 72 (91.1\%) & 7 & \textbf{2} & 48 (60.8\%) \\
    Base $\to$ \bseqshort{1.00} & 54 & 47 (87.0\%) & 7 & 6 & 35 (64.8\%) \\
    $\mathrm{SE}(1.00) \to$ \bseqshort{1.00} & 131 & 120 (91.6\%) & 11 & \textbf{2} & 79 (60.3\%) \\
    $(\mathrm{SE}(1.00)+\mathrm{LE}) \to$ \bseqshort{1.00} & 43 & 36 (83.7\%) & 7 & 6 & 16 (37.2\%) \\
    \bottomrule
  \end{tabular}
\end{table}

\begin{table}[htbp]
  \centering
  \caption{\textbf{Stratified 514-cluster paired bootstrap 95\% confidence intervals and $p$-values (\mbox{$B = 10{,}000$}).} Bold denotes statistically significant accuracy gains or length reductions (95\% CI excludes 0). Shorthand: $\mathrm{SE} = \text{\StratEdit}$, $\mathrm{LE} = \text{\LoopEdit}$. Weighting the three tasks equally (averaging GPQA $T=0$ and $T=0.6$) gives $+6.51$\,pp $[+2.16, +10.83]$ for $\mathrm{SE}(0.75)\seqarrow\mathrm{LE}$ vs.\ Base.}
  \label{tab:bootstrap}
  \footnotesize
  \setlength{\tabcolsep}{4.5pt}
  \resizebox{\linewidth}{!}{%
  \begin{tabular}{@{}lrrrr@{}}
    \toprule
    Comparison ($A - B$) & Pooled $\Delta$pp [95\% CI] & $p$-value & Macro $\Delta$pp [95\% CI] & Mean Len $\Delta$tok [95\% CI] \\
    \midrule
    LE Only $-$ Base & $\mathbf{+6.32}$ $[+3.93,+8.85]$ & $<10^{-4}$ & $\mathbf{+6.64}$ $[+3.66,+9.76]$ & $\mathbf{-1{,}596}$ $[-2{,}003,-1{,}195]$ \\
    $\mathrm{SE}(0.50)$ $-$ Base & $+2.11$ $[-0.28,+4.49]$ & 0.0940 & $+2.01$ $[-0.90,+4.93]$ & $\mathbf{-2{,}313}$ $[-2{,}756,-1{,}876]$ \\
    LE Only $-$ $\mathrm{SE}(0.50)$ & $\mathbf{+4.21}$ $[+1.83,+6.60]$ & 0.0008 & $\mathbf{+4.63}$ $[+2.04,+7.33]$ & $+717$ $[+270,+1{,}153]$ \\
    $\mathrm{SE}(1.00)+\mathrm{LE}$ $-$ Base & $\mathbf{+3.51}$ $[+0.70,+6.32]$ & 0.0142 & $+2.49$ $[-0.68,+5.64]$ & $\mathbf{-4{,}891}$ $[-5{,}412,-4{,}368]$ \\
    \bseqshort{0.75} $-$ Base & $\mathbf{+7.58}$ $[+4.78,+10.39]$ & $<10^{-4}$ & $\mathbf{+7.35}$ $[+3.56,+11.06]$ & $\mathbf{-5{,}120}$ $[-5{,}574,-4{,}675]$ \\
    \bseqshort{0.75} $-$ $\mathrm{SE}(0.75)$ & $\mathbf{+6.74}$ $[+4.07,+9.55]$ & $<10^{-4}$ & $\mathbf{+6.87}$ $[+3.24,+10.57]$ & $\mathbf{-2{,}072}$ $[-2{,}586,-1{,}581]$ \\
    \bseqshort{0.75} $-$ $\mathrm{SE}(0.50)\seqarrow\mathrm{LE}$ & $\mathbf{+2.95}$ $[+0.56,+5.34]$ & 0.0148 & $+2.34$ $[-0.69,+5.30]$ & $\mathbf{-2{,}179}$ $[-2{,}519,-1{,}851]$ \\
    $\mathrm{SE}(0.75)\seqarrow\mathrm{LE}$ $-$ LE Only & $+1.26$ $[-0.84,+3.37]$ & 0.2858 & $+0.70$ $[-2.25,+3.70]$ & $\mathbf{-3{,}524}$ $[-3{,}856,-3{,}203]$ \\
    \bseqshort{1.00} $-$ Base & $\mathbf{+7.30}$ $[+4.35,+10.25]$ & $<10^{-4}$ & $\mathbf{+5.85}$ $[+2.22,+9.45]$ & $\mathbf{-5{,}793}$ $[-6{,}283,-5{,}321]$ \\
    \bseqshort{1.00} $-$ $(\mathrm{SE}(1.00)+\mathrm{LE})$ & $\mathbf{+3.79}$ $[+1.54,+6.18]$ & 0.0006 & $\mathbf{+3.35}$ $[+0.58,+6.16]$ & $\mathbf{-902}$ $[-1{,}281,-557]$ \\
    $\mathrm{SE}(1.00)\seqarrow\mathrm{LE}$ $-$ LE Only & $+0.98$ $[-1.40,+3.37]$ & 0.4600 & $-0.80$ $[-3.98,+2.30]$ & $\mathbf{-4{,}197}$ $[-4{,}552,-3{,}839]$ \\
    \bottomrule
  \end{tabular}}
\end{table}

\begin{table}[htbp]
  \centering
  \caption{\textbf{\texttt{Qwen3.5-35B-A3B} parameter-space (FP64) versus common-prefix output-space geometry ($s=1.00$, 117,174 tokens; corresponds to \S\ref{sec:geometry} and Figure~\ref{fig:geometry}).} Here $\mathrm{SE} = \text{\StratEdit}(1.00)$, $\mathrm{LE} = \text{\LoopEdit}$ Only, and $\Delta_{\mathrm{seq}}$ is the second-stage increment relative to $\mathrm{SE}$. In full 34.66B parameter space, the first two angles are $89.98^\circ$ and $89.97^\circ$.}
  \label{tab:geometry}
  \small
  \resizebox{\linewidth}{!}{%
  \begin{tabular}{@{}lrrr@{}}
    \toprule
    Geometric Metric & GDN Weights $\Delta\theta$ & Hidden $\Delta x$ & Centered Logits $\Delta\tilde{z}$ \\
    \midrule
    $\cos(\mathrm{LE},\; \mathrm{SE})$ & $+0.0012$ ($89.93^\circ$) & $\mathbf{+0.2242}$ ($77.04^\circ$) & $\mathbf{+0.2237}$ ($77.07^\circ$) \\
    $\cos(\Delta_{\mathrm{seq}},\; \mathrm{SE})$ & $+0.0017$ ($89.90^\circ$) & $\mathbf{-0.1826}$ ($100.52^\circ$) & $\mathbf{-0.1838}$ ($100.59^\circ$) \\
    $\cos(\Delta_{\mathrm{seq}},\; \mathrm{LE})$ & $+0.0532$ ($86.95^\circ$) & $+0.0318$ ($88.18^\circ$) & $+0.0317$ ($88.18^\circ$) \\
    Angle to $\mathrm{span}(\mathrm{SE},\, \mathrm{LE})$ (out-of-plane energy) & $86.95^\circ$ (99.72\%) & $\mathbf{78.63^\circ}$ (\textbf{96.11\%}) & $\mathbf{78.56^\circ}$ (\textbf{96.06\%}) \\
    Direct-add ($\mathrm{SE}+\mathrm{LE}$) additivity cosine & $1.0000$ & $\mathbf{0.8625}$ & $\mathbf{0.8614}$ \\
    Direct-add cross-residual $\|\mathcal{R}_{\mathrm{cross}}\|_2 / \|\Delta_{\mathrm{LE}}+\Delta_{\mathrm{SE}}\|_2$ & $0.00\%$ & $\mathbf{50.61\%}$ & $\mathbf{50.80\%}$ \\
    \bottomrule
  \end{tabular}}
\end{table}

\FloatBarrier
\subsection{Late-Stage Loops in Ultra-Long Reasoning (+Late Verification)}
\label{app:late_loops}

As noted in \S\ref{sec:dual_forces}, 6 of the 8 (75\%) residual 32K loops in $\text{\StratEdit}(0.75) \seqarrow \text{\LoopEdit}$ begin past 8K generated tokens (9.3K--25.7K), well beyond its 416--5,824 total-token training fork prefixes (standard $\text{\StratEdit}(1.00) \seqarrow \text{\LoopEdit}$ training forks span 1,336--6,897 total tokens).

To test whether loops emerging past 10K tokens obey the same single-token anti-copy mechanism, we train $\text{\StratEdit}(1.00) \seqarrow \text{\LoopEdit}\text{ (+Late)}$ under the same 36-step budget by mixing 60 early forks with 60 late-stage forks (7.5K--11.7K; 120 sites total) and configuring the 160 clean anchors as 112 standard short traces plus 48 long 16K traces (Table~\ref{tab:hparams}, Tables~\ref{tab:35b_acc}--\ref{tab:35b_len}). On AIME 2024+2025, where ultra-long derivations concentrate, $T=0$ accuracy jumps from 75.0\% to \textbf{85.0\%} ($+6$ net solved, zero regressions, $p = 0.0312$), raising the four-setting macro average to 84.4\% while holding 91.7\% Pass@4 at $T=0.6$ (81.7\% Mean@4, 1.7\% loops). Because total steps remain fixed at 36 while early forks drop from 84 to 60, four early loops reappear on GPQA $T=0$ (81.8\% to 77.8\%, pooled 85.0\%). Ultra-long loops therefore follow the same single-token mechanism, and covering both early and late depths calls for scaling training steps and long-context anchors alongside late forks.

\clearpage
\section{Verbatim Periodic Loop Transcripts: Early-Stage and Late-Stage Examples}
\label{app:examples}

Table~\ref{tab:examples} excerpts six measured \texttt{Qwen3.5-35B-A3B} periodic loops from GPQA-Diamond. Row~1 is the unedited Base trace shown in Figure~\ref{fig:attractor}(a) (16K cap; it locks up identically under 32K on Base, while standalone \LoopEdit{} and $\text{\StratEdit}(0.75) \seqarrow \text{\LoopEdit}$ solve it normally in 17,705 and 11,879 tokens). Rows~2--6 come from 32K residual loops of $\text{\StratEdit}(1.00) \seqarrow \text{\LoopEdit}$, spanning one early-stage case and four ultra-long late-stage cases ($>10\text{K}$ tokens) with periods from 29 to 294 tokens.

\begin{table}[htbp]
  \centering
  \caption{\textbf{Verbatim GPQA-Diamond periodic repetition loop excerpts (0-indexed token positions).}}
  \label{tab:examples}
  \footnotesize
  \setlength{\tabcolsep}{3.5pt}
  \begin{tabularx}{\linewidth}{@{}>{\raggedright\arraybackslash}p{3.08cm}rrr>{\raggedright\arraybackslash\ttfamily\scriptsize\frenchspacing}X@{}}
    \toprule
    \normalfont Source, Temp., Domain (ID) & \normalfont $t_{\mathrm{start}}$ & \normalfont $P$ & \normalfont Tail Len (\%) & \normalfont Verbatim Repeated Segment Excerpt \\
    \midrule
    Base Early $\cdot$ $T=0$ $\cdot$ Org.\ Synth.\ (\#109, 16K) & 5,650 & 72 & 10,734 (65.5\%) & C2 is connected to C6. So the double bond is adjacent to C2. So the double bond is at position 2 relative to C2. So the double bond is between C6 and C5. Wait, C6 is connected to C2. So the double bond is between C6 and C5. \\ \addlinespace[5pt]
    Seq.\ Resid.\ $\cdot$ $T=0$ $\cdot$ Inorg.\ Chem.\ (\#28, 32K) & 1,940 & 66 & 30,828 (94.1\%) & SF\_4 and SF\_6 are the main ones. SF\_2 is unstable. SF\_5 is a radical. SF\_8? No. S\_2F\_\{10\} is a dimer. SF\_5 is not a stable molecule. \\ \addlinespace[5pt]
    Seq.\ Resid.\ $\cdot$ $T=0$ $\cdot$ Stoich.\ (\#18, 32K) & 11,330 & 294 & 21,438 (65.4\%) & Wait, P\_4 + Cl\_2 -> PCl\_3 (6Cl\_2) or PCl\_5 (10Cl\_2). 8 is not 6 or 10. P\_4 + 8Cl\_2? P\_4Cl\_8? P\_4Cl\_8 is not a thing. P\_2Cl\_4 is P\_4 + 4Cl\_2... \\ \addlinespace[5pt]
    Seq.\ Resid.\ $\cdot$ $T=0$ $\cdot$ \newline Mol.\ Bio.\ (\#71, 32K) & 14,914 & 29 & 17,854 (54.5\%) & Wait, GTT is Val. TGG is Trp. TTC is Phe. * Wait, GTT is Val. TGG is Trp. TTC is Phe... \\ \addlinespace[5pt]
    Seq.\ Resid.\ $\cdot$ $T=0.6$ $\cdot$ Org.\ Struct.\ (\#81, 32K) & 16,831 & 148 & 15,937 (48.6\%) & C3 of side chain is CH(Me). C2 of side chain is C(Me)\_2. C1 of side chain is CH\_2. O is 1. C1 is 2. C2 is 3. C3 is 3a... \\ \addlinespace[5pt]
    Seq.\ Resid.\ $\cdot$ $T=0$ $\cdot$ Ring Num.\ (\#127, 32K) & 24,957 & 114 & 7,811 (23.8\%) & C\_4 is attached to C\_3 and C\_5. C\_3 is attached to C\_2 and C\_4. C\_2 is attached to C\_1 and C\_3. C\_1 is attached to C\_2 and C\_6... \\
    \bottomrule
  \end{tabularx}
\end{table}

Both early-stage Base loops and ultra-long late-stage loops lock into fixed-period verbatim cycles once derivation stalls on ring numbering, chemical enumeration, or codon-table verification. Three excerpts (\#109, \#18, and \#71) embed reflection markers such as ``\texttt{Wait,}'' inside the repeating block itself, showing that suppressing reflection tokens at decoding time cannot remove periodic loops and that breaking the attractor in weight space is key.

\end{document}